\documentclass[10pt,twocolumn,letterpaper]{article}

\usepackage[pagenumbers]{cvpr} 

\usepackage[dvipsnames]{xcolor}
\definecolor{darkgreen}{rgb}{0.0,0.5,0.0}

\usepackage{tabularx}
\usepackage{multirow}
\usepackage{amssymb}
\usepackage{pifont}
\newcommand{\cmark}{\ding{51}}
\newcommand{\xmark}{\ding{55}}

\definecolor{cvprblue}{rgb}{0.21,0.49,0.74}
\usepackage[pagebackref,breaklinks,colorlinks,allcolors=cvprblue]{hyperref}

\def\confName{CVPR}
\def\confYear{2027}

\title{Patch-Sheaf Residual Matching for \\ Local-to-Global Coherence in Latent Diffusion Models}

\author{
Tahereh Dehdarirad \hspace{2em} Michael Felsberg \hspace{2em} Bao-Long Tran \hspace{2em} Cuong Le \\[0.5em]
Linköping University, Sweden \\
{\tt\small \{firstname\}.\{lastname\}@liu.se}
}

\begin{document}
\maketitle
\begin{abstract}
Latent diffusion models produce locally plausible contents while distorting structures that extend across spatial regions, \eg roads, lanes, and object boundaries.
We formulate this as a local-to-global incompatibility problem over the patch states of the predicted clean-latent.
Meanwhile, at these structural boundaries or transitions, the target clean-latent exhibits meaningful non-zero relation residuals that can serve as learning targets for addressing the incompatibility problem.
To this end, we first construct cellular sheaves with three relations: neighbouring-edge, parent-region, and square-cell; of which residuals quantify the incompatibility between local patch states.
We match the relation energies, \ie the squared norms of residuals, of the predicted to the target clean-latent, while calibrating per-patch incident-energy distributions and weakly preserving their spatial organization, as auxiliary losses for training the diffusion model.
The generative loss remains active at all diffusion steps, while the auxiliary losses only operate within an signal-to-noise ratio window; followed by a timestep-conditioned tail calibration.
The experiments are conducted on the DeepGlobe Roads, LSUN-Church, and BDD100K datasets, using a diffusion transformer backbone DiT-XL/2.
Compared to no-sheaf configurations under same training protocols, our method significantly reduces the mean FID score by \(11.8\%\), \(12.9\%\), and \(21.4\%\), respectively on the three datasets, while consistently improving other metrics such as KID, CMMD, recall, and coverage.
The code is made public upon acceptance.
\end{abstract}    
\section{Introduction}
\label{sec:intro}

\begin{figure*}[t]
    \centering
    \includegraphics[width=0.8\linewidth]{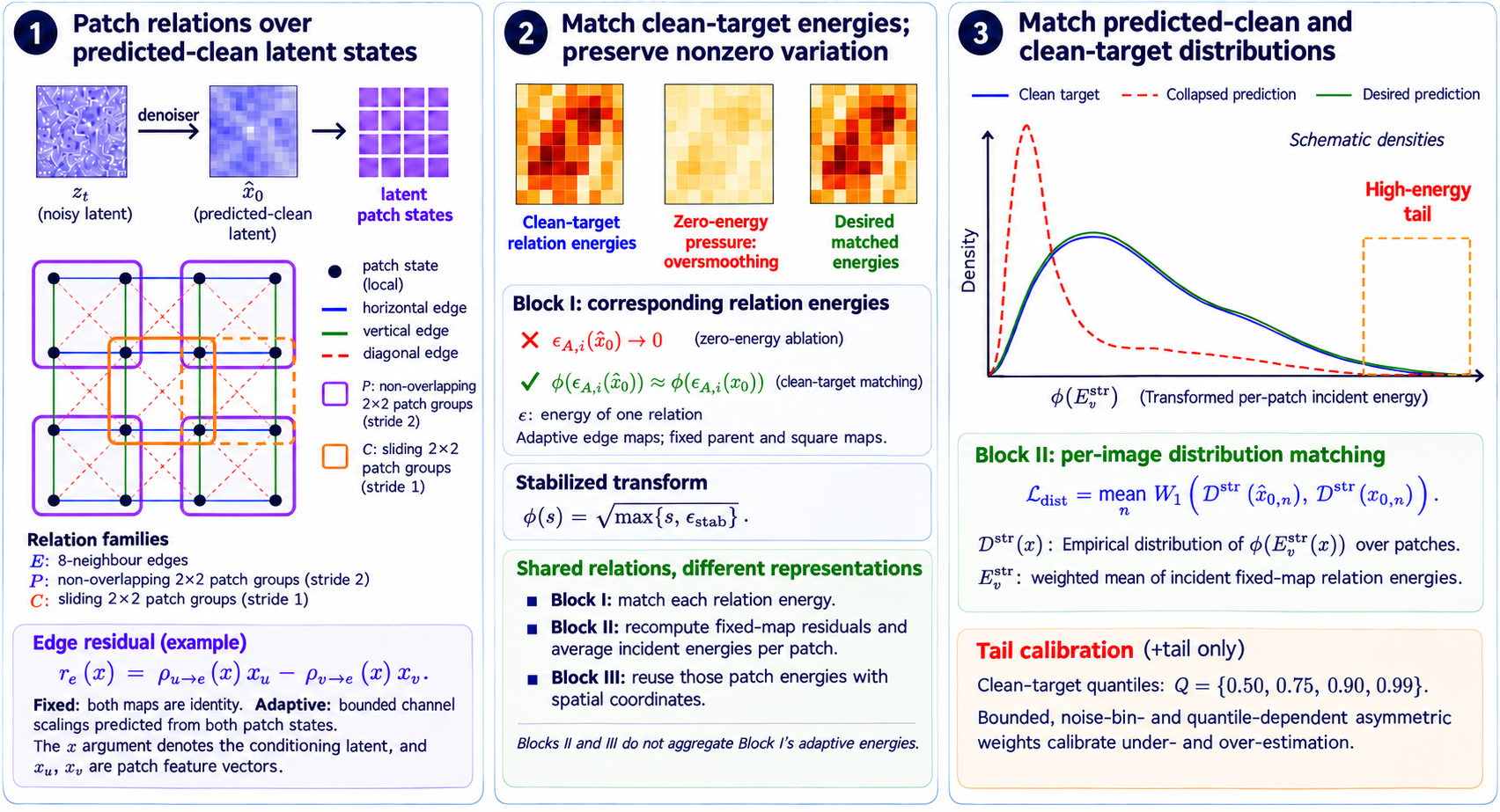}
    \caption{
    The proposed \textbf{patch-sheaf residual matching} to address the local-to-global incompatibility in generative diffusion models.
    The residual-energy of the predicted clean-latent at multiple patch relations (neighbouring-edge, parent-region, and spatial square-cell) are matched to of target clean-latent; followed by the timestep-conditioned tail calibration.}
    \label{fig:sheaf_matching}
\end{figure*}

Diffusion-based generative models achieve high-fidelity image synthesis across unconditional and latent-generation settings~\cite{dhariwal2021diffusion,rombach2022highresolution}.
However, perceptual quality does not necessarily imply coherent spatial structure.
Generators can produce locally plausible regions while distorting structures that extend across them, including roads, lane markings, facades, perspective-aligned contours, and object boundaries.
Existing benchmarks likewise expose weaknesses in spatial relations, attribute binding, and complex scene composition~\cite{huang2023t2icompbench}.
Window-based generation further demonstrates that locally seamless regions can form globally inconsistent outputs when coordination is insufficient \citep{lee2023syncdiffusion}.
These observations identify a local-to-global problem: plausible local content does not guarantee coherent global assembly.
Here, local-to-global coherence refers to structural consistency across multiple adjacent latent patches through overlapping local
relations. Our focus is cross-patch structural compatibility; we do not model arbitrary scene-wide semantic dependencies
or guarantee globally correct scene layouts.

Prior work addresses different aspects of this problem through global-context transformer backbones~\cite{bao2023uvit,peebles2023dit}, cascaded or hierarchical generation~\cite{ho2022cascaded}, synchronization across spatial windows~\citep{bartal2023multidiffusion,lee2023syncdiffusion}, and explicit spatial or topological supervision~\cite{zhang2023controlnet,gupta2025topodiffusionnet}.
For example, Glob-Diffusion uses hierarchical guidance and a region-guided adapter to improve large-scale composition~\citep{kang2026globdiffusion}, whereas
TopoDiffusionNet uses persistent-homology objectives to encourage preservation of connected components and holes~\citep{gupta2025topodiffusionnet}.
These approaches are referenced as broader examples of topology-aware and structurally guided generation.
Their tasks, \ie topology-conditioned mask generation and large-scale image composition, differ from our study of cross-patch compatibility through clean-target sheaf-residual matching.
We investigate cross-patch compatibility using cellular sheaves, representing predicted clean-latent patches as local states linked by sheaf relations.
We match their relation energies to clean-latent targets, preserving meaningful non-zero variation at boundaries and transitions.
To the best of our knowledge, this clean-target sheaf-residual matching formulation has not previously been explored for latent diffusion generation.

A cellular sheaf assigns local state spaces to cells and restriction maps to their relations, thereby specifying when local assignments agree~\cite{curry2014sheaves,hansen2019spectral}.
A globally compatible assignment forms a section, while the cellular co-boundary records violations of the local compatibility.
The associated sheaf-Laplacian quadratic form summarizes their aggregate magnitude~\cite{hansen2019spectral}.
Cellular sheaves have also been used to represent feature compatibility and diffusion in neural systems~\citep{bodnar2022neural}.
This formalism is well suited to image generation, where latent patches encode local information but must assemble into a coherent object, scene, or spatial layout.

We model structural coherence through relationships among spatial patches of a latent image.
Given a predicted clean-latent, we organize its spatial patches into neighbouring-edge, parent-region, and square-cell relations.
Their sheaf residuals quantify local incompatibility, which can reflect meaningful transitions as well as structural distortions, \eg interrupted
roads or misaligned architectural elements~(examples in \cref{fig:boundary_continuation_examples}).
Prior work relates oversmoothing in graph neural networks to sheaf geometry \citep{bodnar2022neural}, while diffusion-based generation and editing
highlight the importance of edge preservation~\cite{vandersanden2025edge,gong2026edge}.
Under our patch relations, clean-latents can retain meaningful non-zero residuals at boundaries and transitions.
We therefore learn to match the relation energies of the predicted clean-latent to of the corresponding target clean-latent, whether zero or non-zero.
In addition to the standard diffusion objective, we design the learning of relation energies as a set of auxiliary losses, operating within as signal-to-noise ratio (SNR) window during the diffusion process, to address the local-to-global compatibility in predicted clean-latent patches
These auxiliary losses calibrate the distribution of patch incident-energy, weakly preserve their spatial organization, while calibrating their tail density.

In summary, our main contributions are:
\begin{itemize}
    \item a novel cellular-sheaf representation of predicted clean-latent patches for modelling cross-patch compatibility, using neighbouring-edge restrictions and parent-region and square-cell relations,
    \item a new data-calibrated objective that matches relation energies to clean targets while preserving meaningful non-zero residual structures, complemented by patch-distribution and spatial matching, with a tail extension for timestep-conditioned calibration and localization,
    \item extensive experiments and ablations where we show major improvements in generation quality and structural coherence over no-sheaf configurations, on the DeepGlobe Roads, LSUN-Church, and BDD100K datasets.
\end{itemize}

\section{Method}
\label{sec:method}

\begin{figure*}[t]
    \centering
    \includegraphics[width=\linewidth]{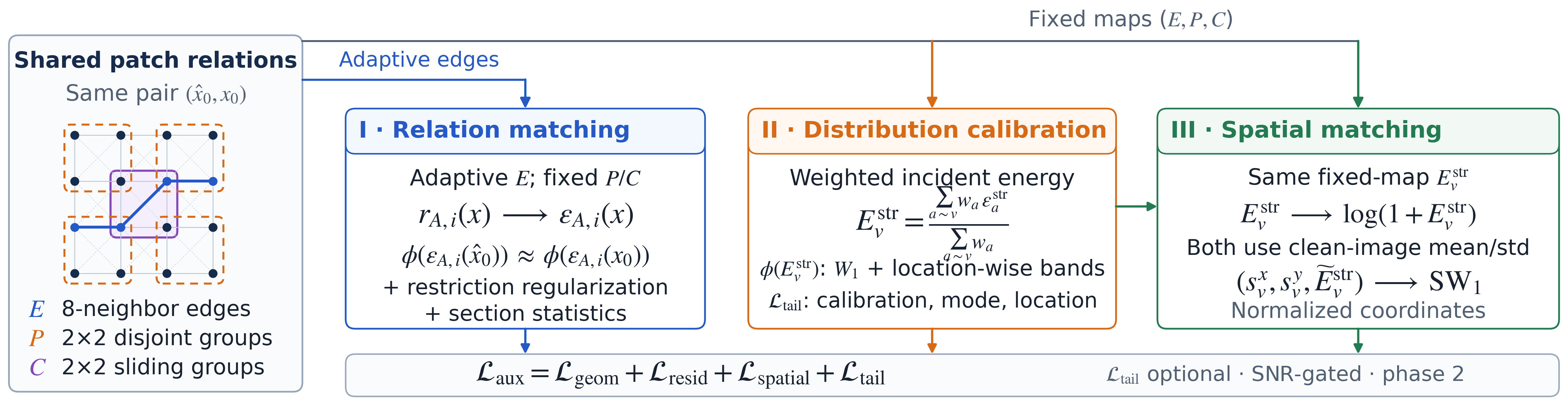}
    \caption{
    An overview of the three proposed patch-sheaf matching objectives computed via three blocks, and sharing the same patch relations.
    \textcolor{blue}{Block I} matches the relation energies via adaptive edge maps,
    \textcolor{orange}{Block II} calibrates the patch-residual distribution using fixed relation maps,
    and \textcolor{darkgreen}{Block III} reuses the incident energy from Block II and compute the spatial patch-residual loss.
    The patch-sheaf auxiliary loss \(\mathcal{L}_{\mathrm{aux}}\) is the sum of the three losses computed from the three blocks, and used to train the latent diffusion model at Phase 2.
    }
    \label{fig:residual_representations}
\end{figure*}

\subsection{Pipeline overview}
\label{subsec:overview}
The pipeline proceeds in two phases: \textbf{Phase 1} -- We train a DiT-XL/2 latent diffusion model~\cite{peebles2023dit} from scratch using only the standard generative objective \(\mathcal{L}_{\mathrm{gen}}\); and \textbf{Phase 2} -- starting from the checkpoint with the lowest Fréchet Inception Distance (FID) from phase 1 as initialization, we continues training with the proposed patch-sheaf residual matching and auxiliary losses while the main generation objective \(\mathcal{L}_{\mathrm{gen}}\) remains active.
In addition to the FID, the remaining image-quality metrics are computed after selection under the fixed evaluation protocol, see~\Cref{subsec:model_variants} for the complete comparisons.
Given a target clean-latent \(x_0\), its noisy realization \(z_t\), and time step \(t\), the model predicts the noise \(\hat{\epsilon}_\theta(z_t,t)\); standard diffusion inversion yields the predicted clean-latent \(\hat{x}_{0,\theta}(z_t,t)\), abbreviated as \(\hat{x}_0\).
\cref{fig:sheaf_matching,fig:residual_representations} summarize the overall principle and residual representations, respectively.
Within an intermediate SNR window, the three blocks in~\cref{fig:residual_representations} compute the auxiliary losses, $L_{aux}$,  between \(\hat{x}_0\) and \(x_0\), specifically: relation energy matching (Block I), patch-residual distribution calibration (Block II), and spatial patch-residual matching (Block III).

\subsection{Patch-Sheaf construction}
\label{subsec:patch-sheaf}

\paragraph{Patch complex and sheaf residuals.}
We construct a finite patch complex over non-overlapping latent patches, obtained by average pooling, \cref{fig:sheaf_matching}.
Let \(V\) denote the patches, \(E\) the neighbouring-edges, \(P\) the non-overlapping parent-regions formed by grouping patches, and \(C\) the sliding \(2\times2\) square-cells. 
Horizontal, vertical, and diagonal edges form an eight-neighbour patch graph. 
Each patch \(v\in V\) carries a state \(x_v\), where \(x\in\{\hat{x}_0,x_0\}\).
For an edge \(e=(u,v)\), the restriction maps \(\rho_{u\to e}\) and \(\rho_{v\to e}\) send \(x_u\) and \(x_v\) to a shared edge space, thus the residual \(r_e(x)\) is defined as
\begin{equation}
    r_e(x) = \rho_{u\to e}(x_u)-\rho_{v\to e}(x_v)~.
    \label{eq:edge_residual}
\end{equation}
The channel-averaged edge-residual energy is \(\varepsilon_e(x)=\|r_e(x)\|_2^2/d\), where \(d\) is the latent dimension.
Analogously, parent \(P\) and cell \(C\) residuals are obtained by comparing neighbouring patch states with its mean parent or cell state.

\paragraph{Relation restriction maps.}
Block I uses feature-conditioned diagonal edge maps \(\rho_{v\to e}(x)=\operatorname{diag}\!\left(\mathbf{1}+\alpha_\rho\tanh(g_{\theta,v\to e}(x))\right)\), where \(\alpha_\rho>0\) bounds the channel-wise deviation from the identity.
Parent-region and square-cell relations use fixed mean centering, while adaptive edge restrictions are regularized toward identity.
For fixed parameters $\theta$ and conditioning sample $s$, $R_{\theta,s}$ is linear in its section argument.
The operator $\Delta_{\theta,s}=R_{\theta,s}^{*}R_{\theta,s}$ admits an exact graph-sheaf Laplacian realization; Appx~A.2 specifies its cell poset, stalks, and restriction maps for all relation families.
Setting $s=x$ makes $x\mapsto R_{\theta,x}x$ generally non-linear.

\paragraph{Residual operator.}
Once the fixed restriction maps and the adaptive maps are instantiated for a sample, we obtain the resulting linear residual operator \(R_A\), with \(A\in\{E,P,C\}\), such that \(R_A(x)\) stacks the relation residuals \(r_A(x)\).
We combine these operators as
\begin{equation}
    R = \left[R_E^\top  \quad  \sqrt{\alpha_{\mathrm{poset}}}\,R_P^\top  \quad  \sqrt{\alpha_{\mathrm{cell}}}\,R_C^\top\right]^\top~.
    \label{eq:residual_operator}
\end{equation}
The coefficients \(\alpha_{\mathrm{poset}}\) and \(\alpha_{\mathrm{cell}}\) scale the parent and cell components relative to the edge component.
For fixed pairwise restrictions, \(R_E^\ast R_E\) is the corresponding sheaf Laplacian \citep{hansen2019spectral,bodnar2022neural}.

\subsection{Patch-sheaf objectives}
\label{subsec:sheaf_objective}

\cref{fig:residual_representations} presents the three auxiliary objective blocks.
They share the \(E/P/C\) relations but use different representations: Block I matches individual relation energies using adaptive edge maps and fixed parent/cell maps; Block II aggregates separately computed fixed-map patch residuals; and Block III augments these patch energies with spatial coordinates.
Neural sheaf models learn feature-conditioned restrictions and can combine learned and fixed transport components~\citep{bodnar2022neural}.
In our design, adaptive edge maps in Block I adjust the edge relationships between local patches.
Blocks II and III use fixed maps so that distributional and spatial calibration share a common measurement rule.
Below, we describe these blocks in detail, with \((z)_+=\max(z,0)\) and \(\lambda\) denotes non-negative loss scaling.

\paragraph{Block I -- Relation-level geometric compatibility.}
With \(A\in\{E,P,C\}\), let \(\varepsilon_{A,i}(x)\) denotes the energy of an \emph{adaptive} relation instance \(i\).
For neighbouring-edge and parent-region relations, \(\varepsilon_{A,i}(x)=\|r_{A,i}(x)\|_2^2/d\); for a square-cell, the mean of four patch-to-cell energies.
Using the stabilized transform \(\phi(s)=\sqrt{\max\{s,\epsilon_{\mathrm{stab}}\}}\), with fixed \(\epsilon_{\mathrm{stab}}>0\), we match the predicted clean and clean energies as:
\begin{equation}
\mathcal{L}_{A} = \operatorname{mean}_{i}
\left[\phi\!\left(\varepsilon_{A,i}(\hat{x}_0)\right) - \phi\!\left(\varepsilon_{A,i}(x_0)\right)\right]^2 .
\label{eq:relation_residual_matching}
\end{equation}
And by treating the clean energies as stop-gradient targets, the complete geometry objective is:
\begin{equation}
\mathcal{L}_{\mathrm{geom}} = \lambda_{\mathrm{geom}}
\left(\mathcal{L}_{E}+\alpha_{\mathrm{poset}}\mathcal{L}_{P}+\alpha_{\mathrm{cell}}\mathcal{L}_{C}\right)
+ \mathcal{L}_{\mathrm{reg}}.
\label{eq:geometric_block}
\end{equation}
where the regularization \(\mathcal{L}_{\mathrm{reg}}\) penalizes the adaptive edge restrictions, discouraging them from trivially cancelling relation residuals (more details in Appx~\ref{app:auxiliary_details}.)

\paragraph{Block II -- Patch-residual distribution calibration.}
Block II recomputes residual energies using identity edge maps and fixed parent and cell constructions; it does not reuse Block I's adaptive edge energies.
For the \emph{fixed} relation set \(\mathcal{I}(v)\) incident to patch \(v\), \(\varepsilon_a^{\mathrm{str}}(x)\) denotes the energy of each relation \(a\), and we define the incident patch energy as:
\begin{equation}
E_v^{\mathrm{str}}(x) = \frac
{\sum_{a\in\mathcal{I}(v)}w_a\varepsilon_a^{\mathrm{str}}(x)}
{\sum_{a\in\mathcal{I}(v)}w_a}~,
\label{eq:incident_residual_energy}
\end{equation}
where the weighting factors \(w_a=\) [$1$, \(\alpha_{\mathrm{poset}}\), or \(\alpha_{\mathrm{cell}}\)] for edge, parent, or cell relations, respectively.

We first match the transformed incident-energy distributions independently for
each image. Defining
\(\mathcal{D}^{\mathrm{str}}_n(x)
=\{\phi(E_v^{\mathrm{str}}(x_n)):v\in V\}\), we use
\begin{equation}
\mathcal{L}_{\mathrm{patchdist}}
=
\operatorname{mean}_{n}
W_1\!\left(
\mathcal{D}^{\mathrm{str}}_n(\hat{x}_0),
\mathcal{D}^{\mathrm{str}}_n(x_0)
\right)~,
\label{eq:patchdist_loss}
\end{equation}
where \(n\) indexes mini-batch sample.
For these equally weighted one-dimensional distributions, \(W_1\) is computed by sorting the two patch-energy vectors and averaging their absolute differences~\cite{peyre2019computational,ramdas2015wasserstein}.
Because sorting discards patch location, we additionally use a location-wise band loss.
At each patch location, it penalizes predicted energies outside the clean \(0.10\)--\(0.90\) quantile band, with an additional penalty above the clean \(0.99\) quantile.
This discourages local residual collapse and extreme amplification without enforcing exact patch correspondence (see Appx~\ref{app:auxiliary_details}).
The residual loss is:
\begin{equation}
    \mathcal{L}_{\mathrm{resid}}
        =\lambda_{\mathrm{patchdist}}\mathcal{L}_{\mathrm{patchdist}}
        +\lambda_{\mathrm{band}}\mathcal{L}_{\mathrm{band}}~.
\end{equation}

The +tail extension also acts on these incident energies (details in Appx~\ref{app:tail_calibration}).
It adds timestep-binned quantile and upper-tail calibration \(\mathcal{L}_{\mathrm{calib}}\), mid- and high-residual mode preservation \(\mathcal{L}_{\mathrm{mode}}\), and high-residual spatial localization \(\mathcal{L}_{\mathrm{loc}}\).
We define the loss as:
\begin{equation}
    \mathcal{L}_{\mathrm{tail}}
        =\lambda_{\mathrm{tail}}\mathcal{L}_{\mathrm{calib}}
        +\lambda_{\mathrm{mode}}\mathcal{L}_{\mathrm{mode}}
        +\lambda_{\mathrm{loc}}\mathcal{L}_{\mathrm{loc}}~.
\end{equation}
\label{eq:residual_block}
The +tail extension uses timestep bins within the same window~\cite{nichol2021improved,choi2022perception,karras2022elucidating,
hang2023efficient}.

\paragraph{Block III -- Spatial patch-residual matching.}
Block III reuses the fixed-map incident energy \(E_v^{\mathrm{str}}\) from Block II and jointly represents residual magnitude
and patch position. 
For a sample \(n\), define \(h_{n,v}(x_n)=\log(1+E_v^{\mathrm{str}}(x_n))\), and let \(\mu_n^{\mathrm{clean}}\) and \(\sigma_n^{\mathrm{clean}}\) be the mean and standard deviation of \(\{h_{n,v}(x_{0,n}):v\in V\}\).
Using these clean statistics to normalize both members of the pair, we form
\begin{equation}
\begin{split}
    & \widetilde E_{n,v}^{\mathrm{str}}(x_n) = \frac{h_{n,v}(x_n)-\mu_n^{\mathrm{clean}}}{\max\{\sigma_n^{\mathrm{clean}}~,\epsilon_{\mathrm{stab}}\}}~,\\
    & p_v(x_n) =\left[\omega_{xy}s_v^x,\,\omega_{xy}s_v^y,\,\omega_r\widetilde E_{n,v}^{\mathrm{str}}(x_n)\right]~.
\end{split}
\label{eq:spatial_residual_point}
\end{equation}
where \(x_n\in\{\hat{x}_{0,n},x_{0,n}\}\) and \(s_v=(s_v^x,s_v^y)\in[0,1]^2\) is the normalized patch coordinate.
The point-space weights \(\omega_{xy}\) and \(\omega_r\) balance spatial position and residual magnitude; both are set to one in the reported models.
The spatial loss is defined as:
\begin{equation}
\mathcal{L}_{\mathrm{spatial}} = \lambda_{\mathrm{joint}} \operatorname{mean}_{n}\mathrm{SW}_1
\left(\{p_v(\hat{x}_{0,n})\},\{p_v(x_{0,n})\}\right),
\label{eq:spatial_block}
\end{equation}
where \(\mathrm{SW}_1\) is the sliced Wasserstein-1 distance.
Shared random projections are used for each predicted-clean/clean pair, providing weak spatial alignment without enforcing exact patchwise equality \citep{deshpande2018sliced,kolouri2018sliced}.

\subsection{SNR-gated phase 2 objective}
\label{sec:snr_gated_objective}
The auxiliary losses are activated only within an intermediate SNR window.
Given the total auxiliary objective as \(\mathcal{L}_{\mathrm{aux}}
=\mathcal{L}_{\mathrm{geom}}+\mathcal{L}_{\mathrm{resid}}
+\mathcal{L}_{\mathrm{spatial}} +\mathcal{L}_{\mathrm{tail}}\),
we formulate the training objective for the diffusion model as:
\begin{equation}
\begin{split}
    & \mathcal{L}(t) = \mathcal{L}_{\mathrm{gen}} + \lambda_{\mathrm{sheaf}}(t)\mathcal{L}_{\mathrm{aux}}, \\
    & \lambda_{\mathrm{sheaf}}(t)=\mathbf{1}\!\left\{0.5\leq\operatorname{SNR}(t)\leq10\right\}~.
\end{split}
\label{eq:full_training_objective}
\end{equation}
Via this formulation, \(\mathcal{L}_{\mathrm{gen}}\) remains active at every timestep, whereas
the auxiliary losses operate only within the selected SNR window.

\section{Experiment setup}
\label{sec:setup}

\subsection{Baseline configurations}
\label{subsec:model_variants}
To assess our main contributions, we compare:
\emph{Phase 1 (P1) continuation}, trained only with \(\mathcal{L}_{\mathrm{gen}}\);
\emph{P1 continuation + staged LR}, which uses the phase 2 learning-rate schedule without auxiliary losses;
\emph{full patch-sheaf}, which adds \(\mathcal{L}_{\mathrm{geom}}\);
and \emph{full patch-sheaf + tail}, which additionally includes the optional \(\mathcal{L}_{\mathrm{tail}}\).
All phase 2 models use the same training protocol and start from the same phase 1 checkpoint, trained as the baseline.
The final models are selected using the joint image-quality and residual-calibration profile.
All experiments are conducted on five different random seeds, and we report the mean and standard deviation.


\subsection{Datasets}
We evaluate three spatially structured image domains.
DeepGlobe Roads~\citep{demir2018deepglobe} contains \(256\times256\) RGB satellite images testing road and land-boundary connectivity.
LSUN-Church Outdoor~\citep{yu2015lsun} tests cross-region architectural alignment, while BDD100K~\citep{yu2020bdd100k} tests lane, boundary, and perspective geometry in heterogeneous street scenes.
Dataset splits, reference sets, and the data used for checkpoint selection and final evaluation are detailed in Appx~\ref{app:cvpr-protocol}.

\subsection{Evaluation metrics}

\subsubsection{Image generation quality}
Under a fixed 50k-sample protocol, we report FID, sFID, Kernel Inception Distance (KID) and CLIP-based Maximum Mean Discrepancy (CMMD), precision, recall, and coverage.
The sFID adds spatial sensitivity to the original FID, while CMMD provides a CLIP-based distributional comparison, and coverage measures representation of the real-data manifold~\cite{nash2021generating,jayasumana2024rethinking,naeem2020reliable}.
Phase 2 checkpoints are selected using the FID and residual-calibration diagnostics; all other metrics are computed only after model selection. 

\subsubsection{Latent patch-residual geometry}
We evaluate residual geometry using fixed clean images, timesteps, and noise samples, enabling paired comparisons across methods and checkpoints.
For a probe time step or SNR bin \(b\), consider \(\widehat{\mathcal D}_b = \{\phi(E_v^{\mathrm{str}}(\hat{x}_{0,n})):n\in b\}\) and \(\mathcal D_b^0 = \{\phi(E_v^{\mathrm{str}}(x_{0,n})):v\in V\}\), we compute:
\begin{equation}
    \textup{ResW1} = W_1(\widehat{\mathcal D}_b,\mathcal D_b^0)~,\,\textup{Mass ratio}=\frac{\operatorname{mean}(\widehat{\mathcal D}_b)}{\operatorname{mean}(\mathcal D_b^0)}~.
\end{equation}
With \(\widehat Q_{b,q}\) and \(Q^0_{b,q}\) are the corresponding residual quantiles, while \(\widehat H_{n,q}=H_q(\hat{x}_{0,n})\) and \(H^0_{n,q}=H_q(x_{0,n})\) are their high-residual patch sets, we additionally compute:
\begin{equation}
\begin{split}
    & \textup{QCE} = \operatorname{mean}_{q}|\widehat Q_{b,q}-Q^0_{b,q}|~, \\
    & \textup{TailIoU}_q=\mathbb E_{n\in b}\operatorname{IoU}(\widehat H_{n,q},H^0_{n,q})~,
\end{split}
\end{equation}
where \(\operatorname{IoU}(A,B)=|A\cap B|/(|A\cup B|+\epsilon)\).
These diagnostics measure residual-distribution agreement, mass preservation, quantile calibration, and high-residual localization, respectively.

\paragraph{Boundary-conditioned residual calibration.}
To test calibration near visible structural transitions, we compute a Sobel edge map for each clean probe image, pool it to the patch grid, and split patches into boundary and non-boundary regions using edge-strength threshold \(q_e\) (\(q_e=0.95\) in the reported results).
For each region, we restrict \(\widehat{\mathcal D}_b\) and \(\mathcal D_b^0\) accordingly and recompute ResW1, QCE, and the residual mass ratio.
This tests whether calibration improves near meaningful image structure rather than only globally.

\subsubsection{Pixel-space structure}
We compare generated and real images using Wasserstein distances  \(\mathrm{SW}_1\) over edge density, boundary contrast, 95th-percentile gradient magnitude, colourfulness, and saturation.
These diagnostics test whether latent improvements yield more data-like visible structure.

\subsubsection{Cross-space micro-level geometry}
We test whether high latent-residual activity aligns with visible edges and whether edge geometry continues coherently across patch boundaries.
\emph{Residual-edge alignment} compares the upsampled high-residual mask \(H_q(x)\) with the image edge map \(\mathcal{E}(x)\). 
We report precision, recall, and \(F_{1,q}=2P_qR_q/(P_q+R_q+\varepsilon)\), where higher \(F_{1,q}\) indicates stronger alignment.
For \emph{patch-boundary coherence}, we match high-gradient pixels \(i=(a,b)\) on opposite sides of each patch boundary.
Let \(\theta=\arctan2(I_y,I_x)\), \(\delta_i=\theta_a-\theta_b\), and \(w_i=\min(\|\nabla I_a\|,\|\nabla I_b\|)\).
We compute:
The axial discrepancy and associated metrics are
\begin{equation}
\begin{aligned}[b]
\Delta\theta_i
&=\frac{1}{2}\left|
\operatorname{atan2}(\sin 2\delta_i,\cos 2\delta_i)
\right|,\\
\mathrm{BAE}
&=\frac{\sum_i w_i\Delta\theta_i^\circ}{\sum_i w_i},
\quad
\mathrm{IPGC}
=\frac{\sum_i w_i\cos(2\Delta\theta_i)}{\sum_i w_i}.
\end{aligned}
\end{equation}
where \(\Delta\theta_i^\circ=(180/\pi)\Delta\theta_i\).
The axial discrepancy treats opposite gradient directions as equivalent.
Lower BAE and higher IPGC indicate more coherent edge continuation across neighbouring patches.

\subsection{Qualitative evaluation}
We provide two supporting qualitative analyses. 
\cref{fig:pixel_space_structure_qualitative} compares fixed-seed samples from the phase 1 baseline, staged-LR control, full patch-sheaf, and +tail models with the same checkpoint, showing that the proposed patch-sheaf significantly improves the generated geometry consistency.
It complements the image-space diagnostics in~\cref{tab:image_space_structure_matched_checkpoints}. 
While using fixed seed ensure fair comparisons, it do not guarantee pixel-wise correspondences between the generative results from respective models.
\cref{fig:boundary_continuation_examples} instead uses paired probes with identical clean images, time steps, and noise to visualize
structure across latent-patch boundaries, complementing the BAE and IPGC results in~\cref{fig:boundary_orientation_alignment}.
These examples provide qualitative support rather than supervised localization or reconstruction evidence.

\begin{table*}[t]
\centering
\footnotesize
\caption{
Matched results over five seeds (SD in parentheses; 50k samples/seed).
P1C: phase 1 continuation; Staged LR: staged learning rate; Sheaf: full patch-sheaf; +tail: Sheaf+tail extension.
KID is scaled by \(10^3\).
}
\label{tab:matched_ablation_all_datasets}
\setlength{\tabcolsep}{1pt}
\begin{tabularx}{\linewidth}{@{\extracolsep{\fill}}llccccccc}
\toprule
& & \multicolumn{3}{c}{Distribution quality} & \multicolumn{2}{c}{Data support} & \multicolumn{2}{c}{Additional} \\
\cmidrule(lr){3-5} \cmidrule(lr){6-7} \cmidrule(lr){8-9}
Dataset & Model & FID \(\downarrow\) & KID \(\downarrow\) & CMMD \(\downarrow\) & Recall \(\uparrow\) & Coverage \(\uparrow\) & sFID \(\downarrow\) & Precision \(\uparrow\) \\
\midrule
\multirow{4}{*}{DeepGlobe}
 & P1C & 106.91 (0.27) & 93.92 (0.57) & 1.999 (0.004) & 0.107 (0.006) & 0.356 (0.004) & 49.40 (0.42) & \textbf{0.386 (0.003)} \\ 
 & Stage LR & 86.92 (4.13) & 71.60 (5.12) & 1.874 (0.076) & 0.167 (0.002) & 0.430 (0.008) & \textbf{40.75 (2.04)} & 0.360 (0.031) \\
 & Sheaf & 77.72 (0.19) & 59.80 (0.08) & 1.786 (0.002) & 0.184 (0.007) & 0.444 (0.004) & 42.47 (0.40) & 0.325 (0.006) \\
 & +tail & \textbf{76.68 (0.58)} & \textbf{58.50 (0.74)} & \textbf{1.772 (0.005)} & \textbf{0.186 (0.003)} & \textbf{0.445 (0.009)} & 42.65 (0.28) & 0.321 (0.008) \\
\midrule
\multirow{4}{*}{LSUN-Church}
 & P1C & 17.39 (0.10) & 14.28 (0.09) & 2.496 (0.003) & 0.368 (0.001) & 0.661 (0.003) & 30.94 (0.13) & 0.545 (0.006) \\
 & Stage LR & 11.79 (0.26) & 8.52 (0.29) & 2.276 (0.020) & 0.407 (0.001) & 0.746 (0.005) & 27.41 (0.22) & \textbf{0.576 (0.002)} \\
 & Sheaf & 10.40 (0.15) & 7.27 (0.17) & 2.182 (0.008) & \textbf{0.442 (0.005)} & 0.749 (0.006) & \textbf{25.21 (0.10)} & 0.543 (0.006) \\
 & +tail & \textbf{10.28 (0.11)} & \textbf{7.09 (0.15)} & \textbf{2.171 (0.009)} & 0.440 (0.001) & \textbf{0.750 (0.005)} & 25.27 (0.12) & 0.542 (0.004) \\
\midrule
\multirow{4}{*}{BDD100K}
 & P1C & 11.81 (0.05) & 8.70 (0.06) & 1.274 (0.004)& 0.442 (0.003) & 0.826 (0.005) & 17.58 (0.03) & 0.599 (0.003) \\
 & Staged LR & 10.63 (0.08) & 7.42 (0.10) & 1.245 (0.004) & 0.448 (0.003) & 0.845 (0.001) & 17.17 (0.03) & 0.610 (0.001) \\
 & Sheaf & 8.63 (0.01) & 5.52 (0.02) & 1.194 (0.001) & 0.472 (0.003) & 0.880 (0.002) & 16.41 (0.03) & 0.622 (0.001) \\
 & +tail & \textbf{8.35 (0.08)} & \textbf{5.28 (0.05)} & \textbf{1.192 (0.001)} & \textbf{0.477 (0.0004)} & \textbf{0.886 (0.002)} & \textbf{16.36 (0.02)} & \textbf{0.623 (0.001)} \\
\bottomrule
\end{tabularx}
\end{table*}

\section{Experiment results}
\label{sec:results}

\begin{figure}[t]
    \centering
    \includegraphics[width=\linewidth]{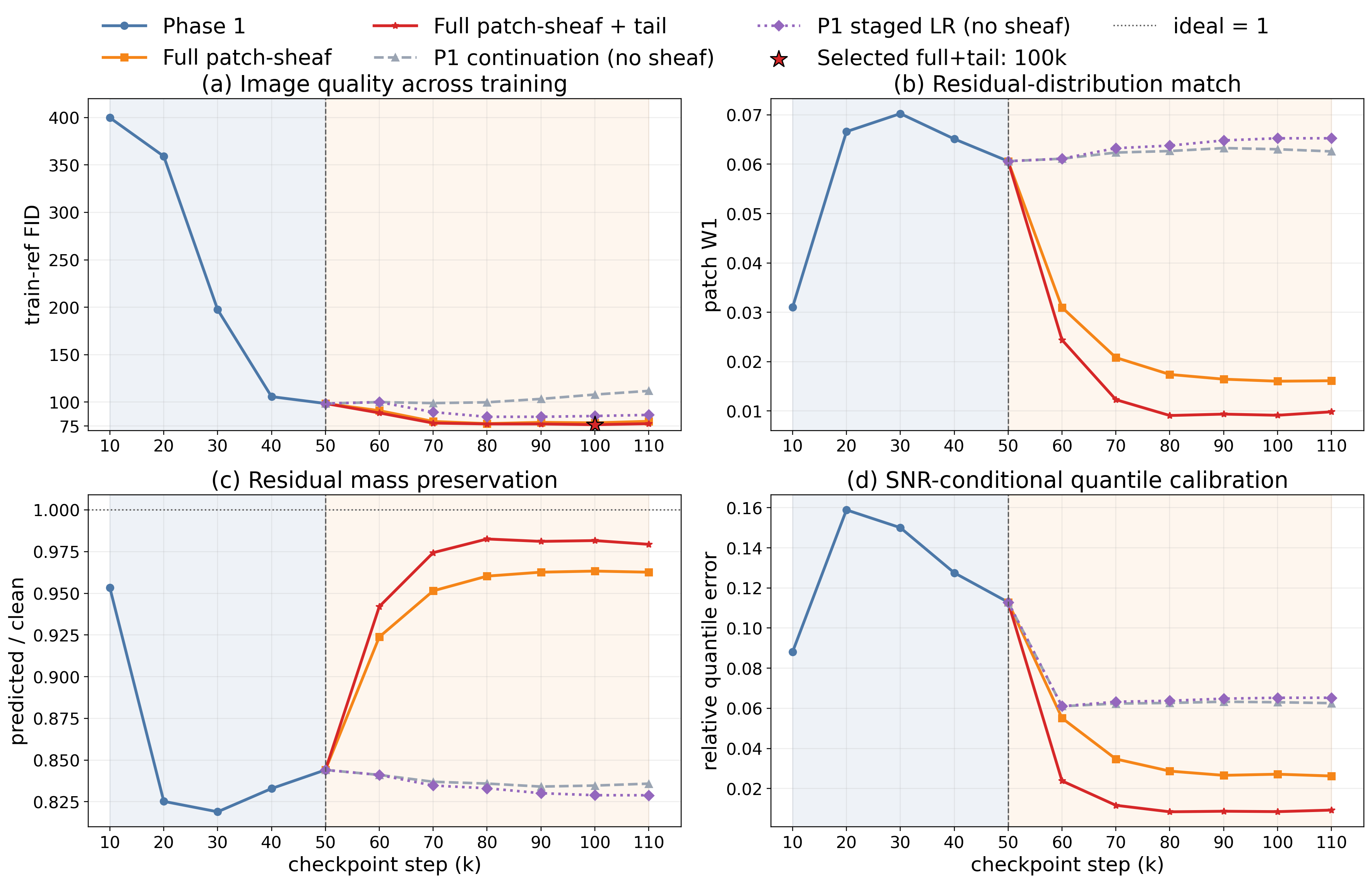}
    \caption{
    Phase transition on the DeepGlobe dataset.
    All phase 2 models are initialized from the pre-trained baseline at step 50k.}
    \label{fig:deepglobe_phase_transition}
\end{figure}

\subsection{Training dynamics and checkpoint selection}
\cref{fig:deepglobe_phase_transition} shows the representative DeepGlobe phase transition (see Appx~\ref{app:additional_phase_transitions} for LSUN-Church and BDD100K).
The dashed line marks the shared Phase 2's initialization.
On DeepGlobe, staged-LR continuation improves over ordinary continuation, while the patch-sheaf branches achieve lower FID and better residual calibration.
We select the final checkpoints jointly based on the FID, residual \(W_1\), mass-ratio proximity to one, and SNR-conditional QCE.
This results in the selected Sheaf+tail checkpoints at 100k, 390k, and 170k total training steps for DeepGlobe, LSUN-Church, and BDD100K, respectively.
Although BDD100K attains a marginally lower FID at 160k, 170k provides the best balance across these metrics.
Checkpoint-selected results are reported in~\cref{tab:main_generation_results}, while we report the matching-step evaluations in~\cref{tab:matched_ablation_all_datasets}.

\begin{table}[t]
\centering
\caption{
Selected checkpoints using 50k generated samples.
P1: phase 1 baseline; Sheaf: full patch-sheaf; +tail: Sheaf+tail extension.
KID is scaled by \(10^3\). \textbf{Bold} marks better phase 2 results.
}
\label{tab:main_generation_results}
\scriptsize
\setlength{\tabcolsep}{1pt}
\begin{tabularx}{\linewidth}{@{\extracolsep{\fill}}llrccccccc}
\toprule
& & & \multicolumn{3}{c}{Distribution quality} & \multicolumn{2}{c}{Data support} & \multicolumn{2}{c}{Additional} \\
\cmidrule(lr){4-6} \cmidrule(lr){7-8} \cmidrule(lr){9-10}
Dataset & Model & Step & FID \(\downarrow\) & KID \(\downarrow\) & CMMD \(\downarrow\) & Rec. \(\uparrow\) & Cov. \(\uparrow\) & sFID \(\downarrow\) & Prec. \(\uparrow\) \\
\midrule
\multirow{3}{*}{DeepGlobe} & P1 & 50k & 97.486 & 85.90 & 1.7132 & 0.124 & 0.436 & 45.634 & 0.4865 \\
 & Sheaf & 80k & 76.245 & 59.11 & \textbf{1.6551} & \textbf{0.189} & \textbf{0.464} & \textbf{41.431} & \textbf{0.3553} \\
 & +tail & 100k & \textbf{76.093} & \textbf{57.73} & 1.7662 & \textbf{0.189} & 0.445 & 42.427 & 0.3249 \\
\midrule
\multirow{3}{*}{LSUN-Church} & P1 & 290k & 18.435 & 15.03 & 2.5573 & 0.347 & 0.635 & 31.693 & 0.5376 \\
 & Sheaf & 390k & 10.337 & 7.13 & 2.1750 & \textbf{0.446} & 0.746 & 25.253 & \textbf{0.5493} \\
 & +tail & 390k & \textbf{10.144} & \textbf{6.94} & \textbf{2.1605} & 0.440 & \textbf{0.755} & \textbf{25.247} & 0.5466 \\
\midrule
\multirow{3}{*}{BDD100K} & P1 & 110k & 12.037 & 8.83 & 1.3132 & 0.440 & 0.819 & 17.644 & 0.5925 \\
 & Sheaf & 170k & 8.614 & 5.54 & 1.1926 & 0.470 & 0.880 & 16.427 & 0.6232 \\
 & +tail & 170k & \textbf{8.273} & \textbf{5.24} & \textbf{1.1909} & \textbf{0.477} & \textbf{0.888} & \textbf{16.374} & \textbf{0.6234} \\
\bottomrule
\end{tabularx}
\end{table}

\subsection{Image quality evaluation}
\label{subsec:results_quality}

\cref{tab:matched_ablation_all_datasets} reports mean and standard deviation over five independent phase 2 training seeds.
\cref{tab:main_generation_results} reports selected checkpoints under the common 50k-sample protocol. 
Relative to staged LR, +tail respectively reduces mean FID by \(11.8\%\), \(12.9\%\), and \(21.4\%\) on DeepGlobe, LSUN-Church, and BDD100K, while consistently improving KID, CMMD, recall, and coverage.
The sFID improves on LSUN-Church and BDD100K but not on DeepGlobe.
Precision decreases on DeepGlobe and LSUN-Church but improves on BDD100K, indicating a dataset-dependent precision--diversity trade-off.

\begin{table}[t]
\centering
\footnotesize
\caption{The comparisons between clean-target matching with direct residual suppression on the DeepGlobe dataset at 100k steps; averaged over $t\in\{150,225,250\}$.}
\label{tab:zero_residual_ablation}
\begin{tabularx}{\linewidth}{@{\extracolsep{\fill}}llcc@{}}
    \toprule
    Depth & Block-I objective & $W_1\downarrow$ & Ratio $\to 1$ \\
    \midrule
    No sheaf & Staged LR & 0.0832 & 0.782 \\
    \midrule
    \multirow{2}{*}{Block I} & Zero residual & 0.0999 & 0.737 \\
     & Clean target & \textbf{0.0665} & \textbf{0.829} \\
    \midrule
    \multirow{2}{*}{Block I--II} & Zero residual & 0.0536 & 0.862 \\
     & Clean target & \textbf{0.0274} & \textbf{0.934} \\
    \midrule
    \multirow{2}{*}{Block I--III} & Zero residual & 0.0451 & 0.885 \\
     & Clean target & \textbf{0.0223} & \textbf{0.948} \\
    \bottomrule
\end{tabularx}
\end{table}

\begin{figure*}[t]
    \centering
    \includegraphics[width=0.8\linewidth]
    {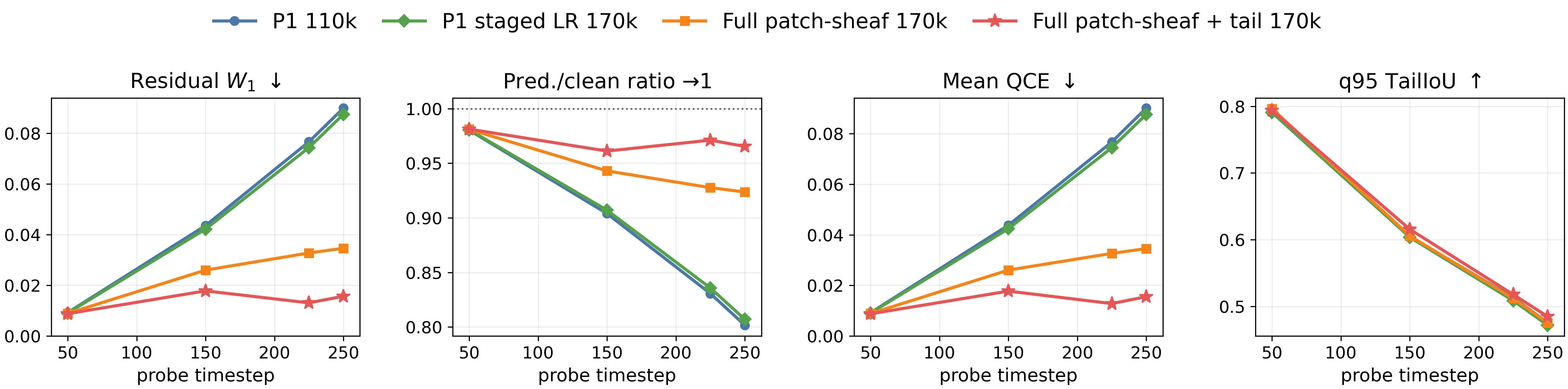}
    \caption{
    SNR-conditional diagnostics on BDD100K.
    Patch-sheaf training reduces residual \(W_1\) and QCE, keeps the mass ratio closer to 1, and improves Tail IoU at $q=0.95$, notably at high-noise timesteps.
    }
    \label{fig:snr_conditional_residual_metrics}
\end{figure*}

\cref{tab:zero_residual_ablation} compares clean-target matching with direct residual suppression on DeepGlobe, changing the Block-I relation objective while holding other enabled losses fixed.
Clean-target matching yields lower residual $W_1$ and mass ratios closer to one at every cumulative depth.
With Blocks I--III, mean $W_1$ decreases by $50.6\%$ and the mass ratio improves from $0.885$ to $0.948$, supporting preservation of meaningful non-zero clean-latent variation.
The ablation for the branches (No sheaf, Block I, Blocks I--II, and Blocks I--III) is presented in Appx.~\ref{app:block_ablation}, with the complete objective lowers FID by \(7.5\%\), \(14.4\%\), and \(19.1\%\) on the three datasets.
Appx.~\ref{app:geometry_attribution} further separates fixed-map calibration from Block I: Blocks II+III alone reduce FID from \(84.083\) to \(78.635\), while adding Block I further reduces it to \(77.787\), indicating complementary contributions.

\begin{table}[t]
    \centering
    \caption{
    Boundary calibration at \(q_e=0.95\).
    B/NB: boundary/non-boundary;
    Red.: \(W_1\) reduction over staged LR.
    }
    \label{tab:boundary_conditioned_residual_calibration}
    \footnotesize
    \setlength{\tabcolsep}{1pt}
    \begin{tabular*}{\linewidth}{@{\extracolsep{\fill}}llccccccc}
    \toprule
    & & \multicolumn{3}{c}{Staged LR} & \multicolumn{3}{c}{Sheaf+tail} & \\
    \cmidrule(lr){3-5} \cmidrule(lr){6-8}
    Data & Reg. & \(W_1\downarrow\) & QCE\(\downarrow\) & Ratio & \(W_1\downarrow\) & QCE\(\downarrow\) & Ratio & Red.\(\uparrow\) \\
    \midrule
    \multirow{2}{*}{\shortstack[c]{DG\\100k}}
     & B & 0.0658 & 0.0664 & 0.8944 & \textbf{0.0211} & \textbf{0.0216} & \textbf{0.9739} & 68.0\% \\
     & NB & 0.0651 & 0.1431 & 0.8228 & \textbf{0.0087} & \textbf{0.0167} & \textbf{0.9775} & 86.6\% \\
    \midrule
    \multirow{2}{*}{\shortstack[c]{LC\\390k}}
     & B & 0.0719 & 0.0976 & 0.8829 & \textbf{0.0218} & \textbf{0.0377} & \textbf{0.9649} & 69.7\% \\
     & NB & 0.0588 & 0.1032 & 0.8697 & \textbf{0.0109} & \textbf{0.0207} & \textbf{0.9758} & 81.4\% \\
    \midrule
    \multirow{2}{*}{\shortstack[c]{BDD\\170k}}
     & B & 0.0614 & 0.0694 & 0.9067 & \textbf{0.0176} & \textbf{0.0200} & \textbf{0.9739} & 71.3\% \\
     & NB & 0.0526 & 0.0902 & 0.8809 & \textbf{0.0134} & \textbf{0.0183} & \textbf{0.9697} & 74.5\% \\
    \bottomrule
    \end{tabular*}
\end{table}

\subsection{Latent patch-residual geometry evaluation}
\cref{fig:snr_conditional_residual_metrics} shows the timestep-conditioned residual diagnostics on BDD100K; the DeepGlobe and LSUN-Church results are provided in Appx.~\ref{app:additional_residual_diagnostics}.
Across all datasets, the no-sheaf controls exhibit high-timestep residual collapse, whereas patch-sheaf training reduces residual \(W_1\) and QCE, keeps the residual-mass ratio closer to one, and improves Tail IoU at $q=0.95$.
\cref{tab:boundary_conditioned_residual_calibration} separates the top \(5\%\) of patches by pooled Sobel strength (\(q_e=0.95\)) from the remaining patches. 
Relative to the matched staged-LR controls, Sheaf+tail reduces boundary-region residual W1 by \(68.0\%\), \(69.7\%\), and \(71.3\%\) on
DeepGlobe, LSUN-Church, and BDD100K, respectively. 
The improvement also holds in non-boundary regions, showing better calibration near structural transitions and smoother regions.

\begin{table}[t]
\centering
\caption{
Matched image-space \(W_1\) distances (\(\downarrow\)); bold marks the best post-transition value.
Steps (P1/P2): DG 50/80k, LC 290/390k, BDD 110/170k.
P1C: continuation; SLR: staged LR; +tail: Sheaf+tail.
}
\label{tab:image_space_structure_matched_checkpoints}
\footnotesize
\setlength{\tabcolsep}{1pt}
\begin{tabularx}{\linewidth}{@{\extracolsep{\fill}}llccccc}
\toprule
Dataset & Model & Edge & Bound. & Grad95 & Color & Sat. \\
\midrule
\multirow{5}{*}{DeepGlobe}
 & P1   & 0.0384 & 0.1492 & 0.2257 & 3.5295 & 0.0237 \\
 & P1C  & 0.0277 & 0.1316 & 0.1891 & 2.3923 & 0.0173 \\
 & SLR  & 0.0284 & 0.1161 & 0.1664 & 2.0461 & 0.0155 \\
 & Sheaf & \textbf{0.0114} & 0.0737 & 0.0649 & \textbf{0.7046} & \textbf{0.0080} \\
 & +tail & 0.0118 & \textbf{0.0726} & \textbf{0.0630} & 0.8340 & 0.0085 \\
\midrule
\multirow{5}{*}{LSUN-Church}
 & P1   & 0.0080 & 0.0647 & 0.0900 & 3.5691 & 0.0229 \\
 & P1C  & 0.0104 & 0.0665 & 0.0875 & 3.9823 & 0.0266 \\
 & SLR  & \textbf{0.0042} & 0.0514 & 0.0750 & 2.4552 & 0.0165 \\
 & Sheaf & 0.0046 & \textbf{0.0324} & \textbf{0.0649} & \textbf{1.4454} & \textbf{0.0089} \\
 & +tail & 0.0044 & 0.0385 & 0.0683 & 1.6593 & 0.0107 \\
\midrule
\multirow{5}{*}{BDD100K}
 & P1   & 0.0024 & 0.0512 & 0.0866 & 2.6705 & 0.0178 \\
 & P1C  & 0.0022 & 0.0546 & 0.0918 & 2.3716 & 0.0167 \\
 & SLR  & 0.0036 & 0.0441 & 0.0893 & 2.1372 & 0.0126 \\
 & Sheaf & 0.0028 & 0.0095 & 0.0306 & 1.1023 & 0.0074 \\
 & +tail & \textbf{0.0021} & \textbf{0.0083} & \textbf{0.0177} & \textbf{0.9878} & \textbf{0.0071} \\
\bottomrule
\end{tabularx}
\end{table}

\begin{figure*}[t]
    \centering
    \includegraphics[width=0.9\linewidth]{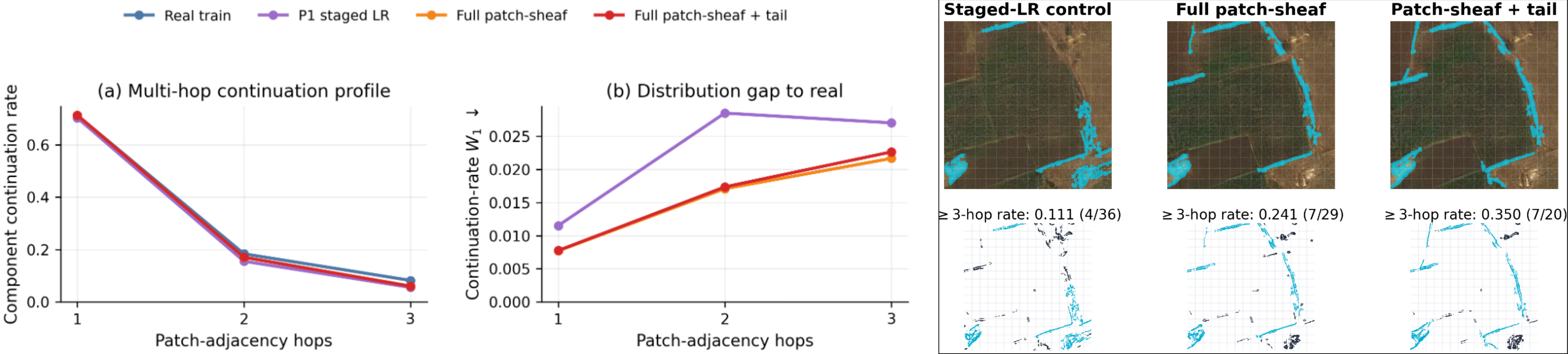}
    \caption{
    DeepGlobe multi-hop continuation.
    (Left) Mean rates beyond one hop (a) and \(W_1\) distribution gaps to real images (b).
    (Right) Multi-hop examples, dark traces are eligible components; cyan traces span at least three patch adjacencies.
    }
    \label{fig:multihop_continuation}
\end{figure*}

\subsection{Pixel-space structure evaluation}
\begin{figure}[t]
    \centering
    \includegraphics[width=\linewidth]
    {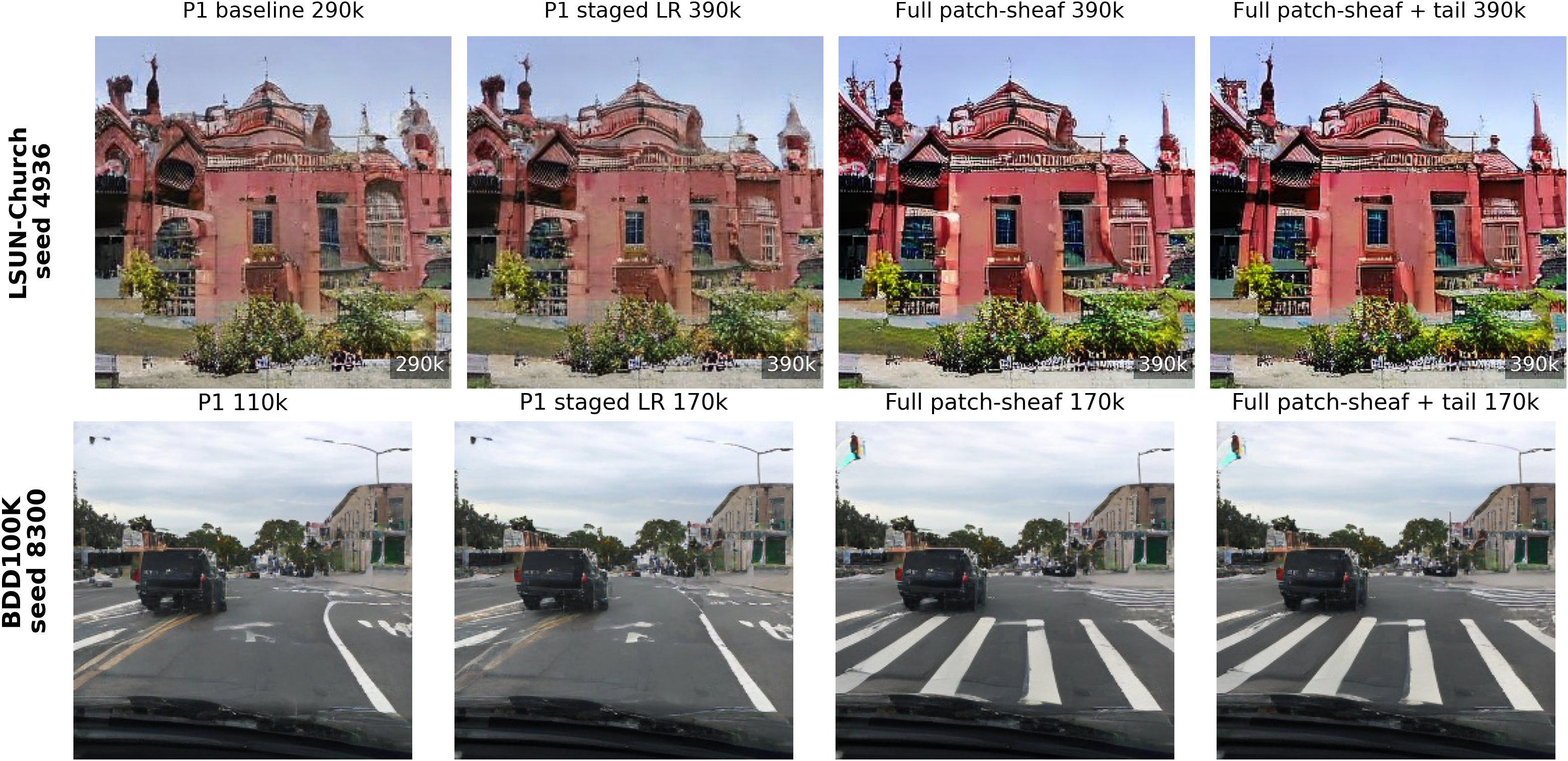}
    \caption{
    Matched LSUN-Church and BDD100K examples.
    Sheaf variants improve facade contrast and crosswalk/lane geometry over staged LR and phase 1 continuation.
    }
    \label{fig:pixel_space_structure_qualitative}
\end{figure}

\cref{tab:image_space_structure_matched_checkpoints} compares generated and real distributions using Wasserstein distances over edge density, boundary contrast, 95th-percentile gradient magnitude, colourfulness, and saturation.
On DeepGlobe and BDD100K, both patch-sheaf variants improve all five diagnostics relative to the staged-LR controls. On LSUN-Church, staged LR gives the lowest edge-density distance, while patch-sheaf training substantially improves the remaining boundary, gradient, color, and saturation statistics.
These results indicate a structural improvement beyond schedule changes alone.
\cref{fig:pixel_space_structure_qualitative} shows visibly greater colour saturation and sharper facade boundaries on LSUN-Church, and clearer, more coherent crosswalk and lane markings on BDD100K for the patch-sheaf variants. Shared seeds facilitate comparison but do not imply pixel-wise correspondence.

\subsection{Multi-hop patch continuation}
\label{subsec:multihop_continuation}
BAE and IPGC test a single patch boundary.
We additionally define the \(k\)-hop rate as the fraction of \(q_e=0.95\) Sobel components spanning at least \(k\) adjacencies on the \(16\times16\) patch grid.
\cref{fig:multihop_continuation} (right) show RGB overlays and trace maps mark components spanning at least three adjacencies in cyan and dark traces denote all eligible components; while (left) provides the aggregate evidence.
\cref{fig:multihop_continuation} panel (a) reports mean rates at two and three hops, where proximity to the real-image curve is desirable; panel (b) reports the corresponding \(W_1\) distribution gap, where lower is better.
Relative to staged LR, Sheaf+tail reduce this gap by \(40.1/39.1\%\) at two hops and \(19.9/16.2\%\) at three hops.
Thus, the local objective measurably improves continuation beyond immediate neighbours, although not explicitly model arbitrary scene-wide dependencies. 

\subsection{Cross-space micro-level geometry evaluation}
\begin{figure}[t]
    \centering
    \includegraphics[width=\linewidth]{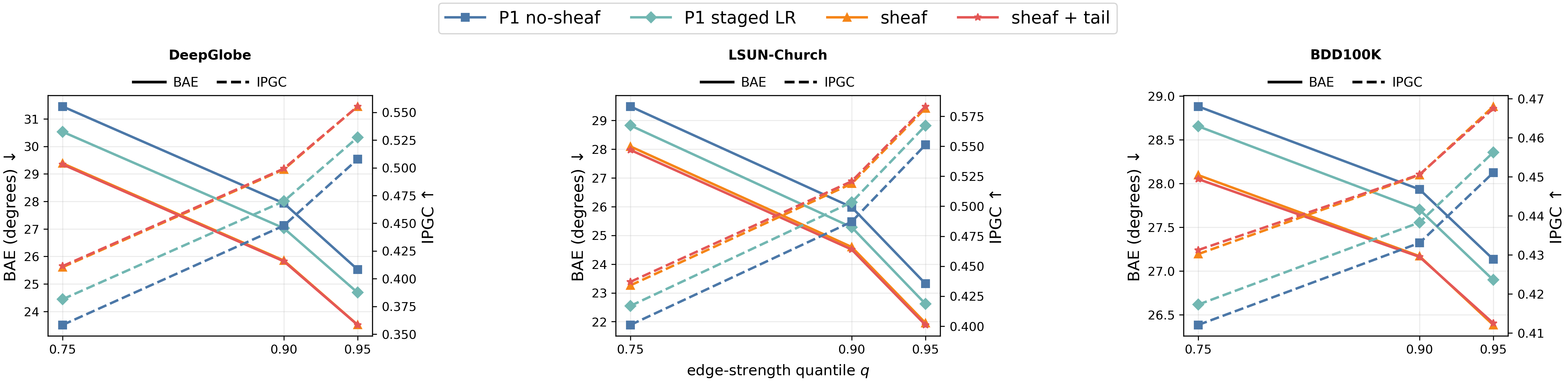}
    \caption{Patch-boundary orientation coherence at selected checkpoints.
    Lower BAE and higher IPGC indicate more coherent edge continuation across patch boundaries.}
    \label{fig:boundary_orientation_alignment}
\end{figure}

\begin{figure}[t]
    \centering
    \includegraphics[width=\linewidth]{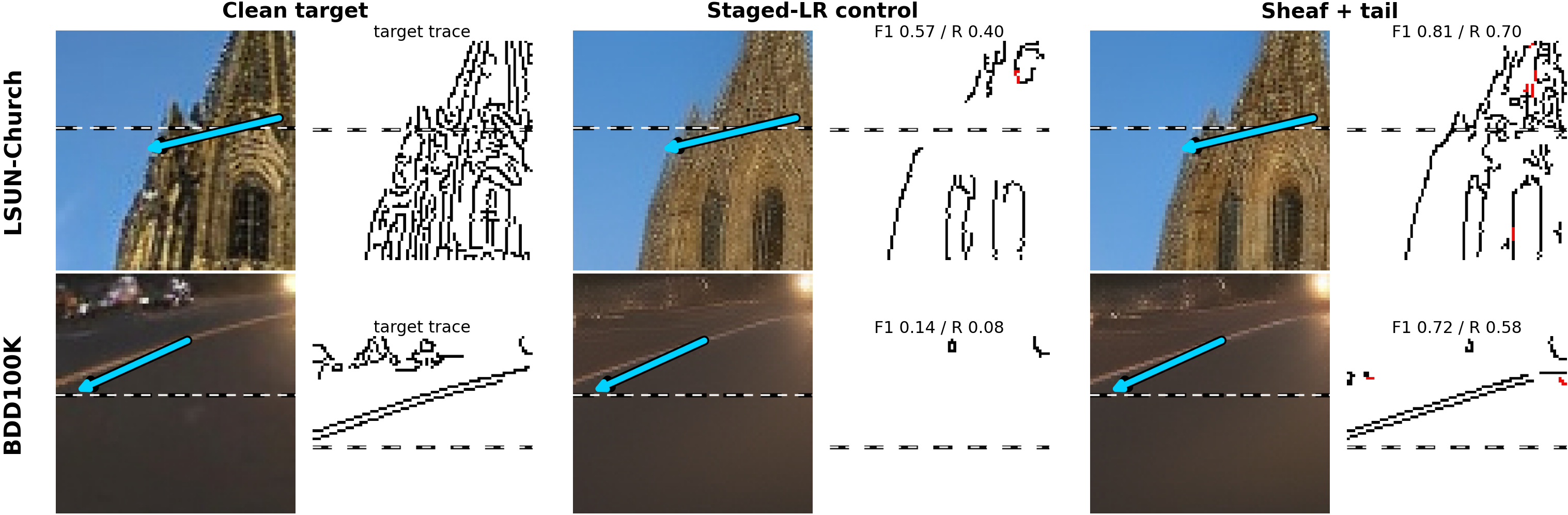}
    \caption{
    Fixed-probe boundary continuation on LSUN-Church and BDD100K. Dashed lines
    mark patch boundaries; arrows identify crossing structures; and black/red
    traces denote matched/unmatched edges. Staged-LR control fails to recover patch connectivity, and transitions.
    }
    \label{fig:boundary_continuation_examples}
\end{figure}

\cref{fig:boundary_orientation_alignment} reports patch-boundary orientation coherence at the selected checkpoints.
Across all datasets, the patch-sheaf variants reduce BAE and increase IPGC relative to the no-sheaf controls, with Sheaf+tail giving the strongest overall results.
This indicates more coherent continuation of visible edge geometry across neighbouring patch regions.
\cref{fig:boundary_continuation_examples} provides paired fixed-probe examples on LSUN-Church and BDD100K.
Compared to staged LR, patch-sheaf recovers clearer target-aligned traces across the marked patch boundaries, consistent with aggregate BAE and IPGC.

\section{Conclusion}
\label{sec:conclusion}
We introduced patch-sheaf residual matching as an auxiliary objective to improve cross-patch structural coherence in diffusion latents, preserving meaningful clean-latent relation energies.
Compared to baselines, the proposed method reduces mean FID by \(11.8\%\), \(12.9\%\), and \(21.4\%\) on DeepGlobe Roads, LSUN-Church, and BDD100K, respectively, while consistently improving KID, CMMD, recall, and coverage.
Fixed-probe and cumulative-block analyses connect these gains to improved residual calibration, while the zero-residual ablation shows that directly suppressing relation energies causes residual collapse.
Although the proposed relations are local, the DeepGlobe multi-hop analysis shows improved structural continuation across two/three patch adjacencies, providing empirical evidence of consistency beyond immediate neighbour.
Future work can incorporate long-range relations and evaluate on different architectures.

\newpage

\section*{LLM Usage Statement}


In this work, we only use LLMs for polishing author-produced contents, including written texts, figures and visualizations.
{
    \small
    \bibliographystyle{ieeenat_fullname}
    \bibliography{main}
}

\clearpage
\maketitlesupplementary
\appendix

\section*{LLM Usage Statement}
In this work, we only use LLMs for polishing author-produced contents, including written texts, figures and visualizations.
We use the ChatGPT plus (OpenAI).

\section{Appendix}
\subsection{Dataset Splits and Evaluation Protocol}
\label{app:cvpr-protocol}
\cref{tab:cvpr-reference-sets} summarizes the data used for training, checkpoint selection, and final evaluation.
\paragraph{Training data and preparation.}
All models use data from the provided training partitions.
DeepGlobe contains 8,192 tiles from 877 source images, extracted at $256\times256$ resolution with stride 256, mask threshold
128, and minimum road-pixel fraction 0.002.
LSUN-Church uses resize/center-crop preprocessing; BDD100K uses a centered $720\times720$ crop resized to $256\times256$. Training includes
random horizontal flips and normalization to $[-1,1]$.

\begin{table*}[t]
\centering
\color{black}
\small
\setlength{\tabcolsep}{5pt}
\caption{Data used for training, checkpoint selection, and
final evaluation. Each evaluated checkpoint contributes
50,000 generated images.}
\label{tab:cvpr-reference-sets}
\begin{tabular}{@{}lrp{3.0cm}p{6.7cm}@{}}
\toprule
Dataset & Training data & Checkpoint Selection
& Final evaluation references \\
\midrule
DeepGlobe & 8,192 tiles & Training data
& 8,192 tiles from 4,062 source images never used for model training \\
LSUN-Church & 126,227 images & Training data
& Fixed subset of 20,000 training images \\
BDD100K & 70,000 images & Training data
& All 10,000 official validation images \\
\bottomrule
\end{tabular}
\end{table*}

\paragraph{Evaluation reference sets.}
For DeepGlobe, we exclude all 877 model-training source images
before preparing evaluation tiles from unused sources in the
official training partition. We apply the same tiling and
road-content criteria and sample 8,192 tiles without replacement
using seed 0. Source-ID and file-hash checks confirm no overlap
between training and evaluation sources. BDD100K uses its
complete official validation partition, with the same
preprocessing as training. Reference membership and counts
are fixed across compared methods within each dataset.

For LSUN-Church, the official validation partition contains
only 300 images, which ~\cite{ho2022cascaded} identify as the reason for
large validation-reference FID scores.
We therefore use training-derived references for the principal
evaluation, following the LSUN evaluation practice of
LDM~\cite[App.~E.3.1]{rombach2022highresolution}.

\paragraph{Checkpoint selection and evaluation.}
As detailed in Section~4.1 of the main paper, phase-1 initialization uses the
lowest observed FID, and principal phase-2 endpoints use
training-reference FID and residual-calibration diagnostics
($W_1$, mass ratio, and QCE). Training-reference FID selection
has precedent in Hu et al.~\cite[App.~B]{hu2023selfguided}.
Matched branches use common total training steps of 100k,
390k, and 170k for DeepGlobe, LSUN-Church, and BDD100K,
respectively. The DeepGlobe and BDD100K evaluation sets are
applied to these fixed checkpoints without further checkpoint
selection. Component ablations use matched endpoints without
per-variant selection.

\paragraph{Sampling and aggregation.}
We use DiT-XL/2 and a frozen
\texttt{stabilityai/sd-vae-ft-ema} VAE, with
$4\times32\times32$ latents scaled by 0.18215 and
$256\times256$ RGB outputs. Sampling uses EMA weights,
50 respaced ancestral steps, CFG scale 1.0 (no guidance),
and global sampling seed 0. Each checkpoint contributes
50,000 generated images. Main matched-comparison results are reported as mean
$\pm$ sample standard deviation across phase-2 training
seeds. The same generated samples are reused
when comparing reference sets; standard deviations quantify
variation across training seeds for each fixed reference set.

\subsection{Explicit Sheaf Construction and Conditional Laplacian}
\label{app:explicit-sheaf}

\paragraph{Patch states and residuals.}
At each patch scale and configured shift, let $V$ denote the
valid patch grid and $x_v\in\mathbb{R}^d$ its average-pooled
patch states, where $d$ is the number of latent channels.
All linearity statements concern these section variables.
Let $E$ contain the eight-neighbor pairs, $P$ the
non-overlapping $2\times2$ parent groups, and $C$ the sliding
$2\times2$ groups. Incomplete parent groups are discarded.
For $g\in P\cup C$, define
\begin{equation}
\mu_g(x)=\frac{1}{|g|}\sum_{v\in g}x_v.
\end{equation}
Suppressing $\theta$ in the notation, fix a conditioning
sample $s$. The implemented relation energies are
\begin{align}
\varepsilon^E_e(x;s)
&=\frac{1}{d}\|r_e(x;s)\|^2,\\
\varepsilon^P_{v,p}(x)
&=\frac{1}{d}\|x_v-\mu_p(x)\|^2,\quad v\in p,\\
\varepsilon^C_c(x)
&=\frac{1}{4d}\sum_{v\in c}\|x_v-\mu_c(x)\|^2.
\end{align}
Thus parent energies are childwise, whereas each square
energy averages its four child deviations.

\paragraph{Cell poset, stalks, and restrictions.}
Construct an augmented graph with vertices
$\widetilde V=V\sqcup P\sqcup C$ and edges consisting of $E$,
$(v,p)$ for $v\in p$, and $(v,c)$ for $v\in c$.
Parent and square vertices remain distinct even when their
members coincide. The cell poset is the graph's vertices
and edges ordered by endpoint incidence.

Assign the stalk $\mathbb{R}^d$, with its Euclidean inner
product, to every vertex and edge. Original edges use the
feature-conditioned restrictions $\rho_{u\to e}(s)$ and
$\rho_{v\to e}(s)$ defined in the main text.
On each parent-incidence edge, both endpoint restrictions
are $\sqrt{\alpha_{\mathrm{poset}}}I_d$; on each
square-incidence edge, both are
$(\sqrt{\alpha_{\mathrm{cell}}}/2)I_d$.
Self-restrictions are identities. As this is a
one-dimensional incidence poset, these assignments define
a cellular sheaf. Here square groups are represented by
aggregate vertices; the construction introduces no
two-dimensional faces.

\paragraph{Coboundary and the implemented operator.}
For an augmented section $z=(x,y_P,y_C)$, choose
orientations giving
\begin{align}
(\delta_s z)_e
 &=\rho_{u\to e}(s)x_u-\rho_{v\to e}(s)x_v,\\
(\delta_s z)_{(v,p)}
 &=\sqrt{\alpha_{\mathrm{poset}}}(x_v-y_p),\\
(\delta_s z)_{(v,c)}
 &=\frac{\sqrt{\alpha_{\mathrm{cell}}}}{2}(x_v-y_c).
\end{align}
Then $L_s^{\mathrm{aug}}=\delta_s^*\delta_s$ is the
degree-zero sheaf Laplacian on augmented sections.
The implementation sets aggregate states to their means
through the linear map
\begin{equation}
Tx=\bigl(x,(\mu_p(x))_{p\in P},(\mu_c(x))_{c\in C}\bigr).
\end{equation}
Consequently,
\begin{align}
R_s&=\delta_sT,\\
\Delta_s&=R_s^*R_s=T^*L_s^{\mathrm{aug}}T.
\label{eq:conditional-sheaf-reduction}
\end{align}
In the main-text stacked operator, $R_P$ stacks
child-minus-parent vectors and $R_C$ stacks half of each
child-minus-square vector. The latter factor accounts
for the four-child average, giving
\begin{align}
\frac{1}{d}\|R_sx\|^2
={}&\sum_{e\in E}\varepsilon^E_e(x;s)\notag\\
 &+\alpha_{\mathrm{poset}}
   \sum_{p\in P}\sum_{v\in p}\varepsilon^P_{v,p}(x)\notag\\
 &+\alpha_{\mathrm{cell}}
   \sum_{c\in C}\varepsilon^C_c(x).
\end{align}

\paragraph{Exact Laplacian realization on patch vertices.}
The identity
\begin{equation}
\sum_{v\in g}\|x_v-\mu_g(x)\|^2
=\frac{1}{|g|}
 \sum_{\{u,v\}\subset g}\|x_u-x_v\|^2
\end{equation}
replaces each parent group $p$ by a clique with endpoint
restrictions $\sqrt{\alpha_{\mathrm{poset}}/|p|}I_d$,
and each square by a clique with endpoint restrictions
$(\sqrt{\alpha_{\mathrm{cell}}}/4)I_d$.
Retain the adaptive edges in $E$ and distinct edge copies
for different groups. The resulting graph sheaf on $V$
has coboundary $B_s$ satisfying $B_s^*B_s=\Delta_s$.

Thus the implemented Gram operator is both a reduction
of the augmented sheaf Laplacian and an exact graph-sheaf
Laplacian on patch states. This equivalence concerns the
quadratic operator; training still transforms and matches
the original childwise and squarewise energies before
averaging within families.

For fixed $\theta$ and $s$, these operators are linear
and their Laplacians are positive semidefinite.
Conditioning on $s=x$ produces a sample-dependent family
with generally nonlinear residual map
$x\mapsto R_{\theta,x}x$.
Prediction and clean-target restrictions are instantiated
separately through the same predictor, with the clean-target
branch evaluated without gradients.

\subsection{Auxiliary-Loss Implementation Details}
\label{app:auxiliary_details}

\paragraph{Section statistics.}
The section-statistics loss is computed from the same pooled patch states used
by the sheaf. For each patch scale, it matches the predicted-clean and clean
per-channel spatial means and standard deviations using mean absolute error.
It additionally matches quantiles of the patch-state norms. The losses are
averaged across the active patch scales.

\paragraph{Transport implementations.}
The one-dimensional patch-distribution loss sorts the transformed incident
energies independently for each image and computes their mean absolute
difference. For spatial matching, predicted-clean and clean point sets are
projected onto shared random unit directions in \(\mathbb{R}^3\). Each
projection is sorted over patches, and the absolute differences are averaged
over samples, patches, and projection directions.

\paragraph{Regularization loss}
The regularization loss from~\cref{eq:geometric_block} is:
\begin{equation}
    \mathcal{L}_{\mathrm{reg}} = \lambda_{\rho}\mathcal{L}_{\rho} + \lambda_{\mathrm{stat}}\mathcal{L}_{\mathrm{stat}}~.
\end{equation}
Here, \(\mathcal{L}_{\rho}\) penalizes the outputs parameterizing the adaptive edge restrictions, keeping the maps near identity and discouraging them from trivially cancelling relation residuals.
The term \(\mathcal{L}_{\mathrm{stat}}\) matches aggregate patch-state statistics.

\paragraph{Location-wise residual bands.}
For patch \(v\), let
\(\hat E_{n,v}=\phi(E_v^{\mathrm{str}}(\hat{x}_{0,n}))\), and let
\(q_{\ell}(v)\), \(q_h(v)\), and \(q_{\mathrm{ext}}(v)\) be the \(0.10\),
\(0.90\), and \(0.99\) quantiles, respectively, of the transformed clean
energies
\(\{\phi(E_v^{\mathrm{str}}(x_{0,n}))\}_n\) across the mini-batch. We use
\begin{equation}
\begin{aligned}
\mathcal{L}_{\mathrm{band}}
=\operatorname{mean}_{n,v}\Big[&
 w_{\mathrm{under}}\big(q_{\ell}(v)-\hat E_{n,v}\big)_+^2\\
 &+w_{\mathrm{over}}\big(\hat E_{n,v}-q_h(v)\big)_+^2\\
 &+w_{\mathrm{over}}\big(\hat E_{n,v}-q_{\mathrm{ext}}(v)\big)_+^2\Big].
\end{aligned}
\label{eq:band_loss}
\end{equation}
Thus, energies within the clean \(0.10\)--\(0.90\) range receive no band
penalty; energies above the \(0.99\) quantile receive both upper-tail
penalties. The weights \(w_{\mathrm{under}}\) and \(w_{\mathrm{over}}\)
control the relative costs of residual collapse and amplification.

\paragraph{Relation weights and restriction maps.}
Edges have unit weight, and we use
\(\alpha_{\mathrm{poset}}=\alpha_{\mathrm{cell}}=0.25\) for the parent and
square-cell relations in the reported models. Block I uses adaptive diagonal
edge restrictions, bounded around and regularized toward the identity, together with fixed mean-centering operators for parent
and square relations. Blocks II and III
instead recompute identity-based edge residuals and aggregate all incident
relation energies using normalization by weighted patch degree.

\subsection{Timestep-Conditioned Tail Calibration}
\label{app:tail_calibration}

The \(+\)tail terms use transformed incident energies within
\(50\leq t\leq250\), intersected with the active SNR window.
Calibration uses quantiles
\(\mathcal{Q}=\{0.50,0.75,0.90,0.99\}\) and timestep-bin edges
\((50,100,200,240,250)\). Let \(\mathcal{B}\) contain the nonempty bins,
\(\delta_{n,q}=Q_{n,q}^{\mathrm{pred}}-Q_{n,q}^{\mathrm{clean}}\), and
\(T_{n,q}^{\mathrm{pred}}\), \(T_{n,q}^{\mathrm{clean}}\) denote the
corresponding upper-tail means. We use
\begin{equation}
\begin{aligned}
\mathcal{L}_{\mathrm{calib}}
={}&\operatorname{mean}_{b\in\mathcal{B}}
\operatorname{mean}_{n\in b,\,q\in\mathcal{Q}}\Big[
 w_{b,q}^{-}(-\delta_{n,q})_+\\
 &+w_{b,q}^{+}(\delta_{n,q})_+
 +w_{b,q}^{T}(T_{n,q}^{\mathrm{clean}}-T_{n,q}^{\mathrm{pred}})_+\Big].
\end{aligned}
\label{eq:appendix_calibration_loss}
\end{equation}
Each tail mean averages the largest
\(\max\{1,\operatorname{round}((1-q)|V|)\}\) energies.
The separate symmetric quantile-loss weight is zero in the reported models.
Averaging is performed within each bin and then equally across nonempty bins.

The asymmetric weights adapt using the detached relative error
\(e_{b,q}=\operatorname{mean}_{n\in b}
\delta_{n,q}/\max\{|Q_{n,q}^{\mathrm{clean}}|,
\epsilon_{\mathrm{stab}}\}\):
\begin{equation}
\begin{aligned}
w_{b,q}^{-}
 &=\operatorname{clip}(\bar w_{b,q}^{-}e^{-\eta e_{b,q}},w_{\min},w_{\max}),\\
w_{b,q}^{+}
 &=\operatorname{clip}(\bar w_{b,q}^{+}e^{\eta e_{b,q}},w_{\min},w_{\max}).
\end{aligned}
\label{eq:adaptive_tail_weights}
\end{equation}
We use \(\eta=1\), \(w_{\min}=0.25\), and \(w_{\max}=3\).
Clean targets and effective calibration weights are detached.

The mode loss \(\mathcal{L}_{\mathrm{mode}}\) uses squared hinge penalties
when clean mid- or high-residual patches fall below their respective
per-image clean \(0.75\) or \(0.95\) quantile thresholds.
The localization loss \(\mathcal{L}_{\mathrm{loc}}\) combines squared
penalties for missed high-residual patches, false positives outside a
one-patch-radius neighbourhood of clean high-residual patches, and
normalized residual-map mismatch. These terms use interior patches;
a separate border penalty suppresses above-threshold energies on the
one-patch-wide outer border. Map normalization uses the clean
\(0.75\)--\(0.95\) quantile range and clips values to \([-4,4]\).
Localization coefficients differ between \(t\leq200\) and \(t>200\).
The three losses are combined as specified in the main paper.

\subsection{Additional Phase-1 to Phase-2 Training Dynamics}
\label{app:additional_phase_transitions}

\begin{figure*}[t]
    \centering
    \includegraphics[
        width=\linewidth,
        height=0.64\textheight,
        keepaspectratio
    ]{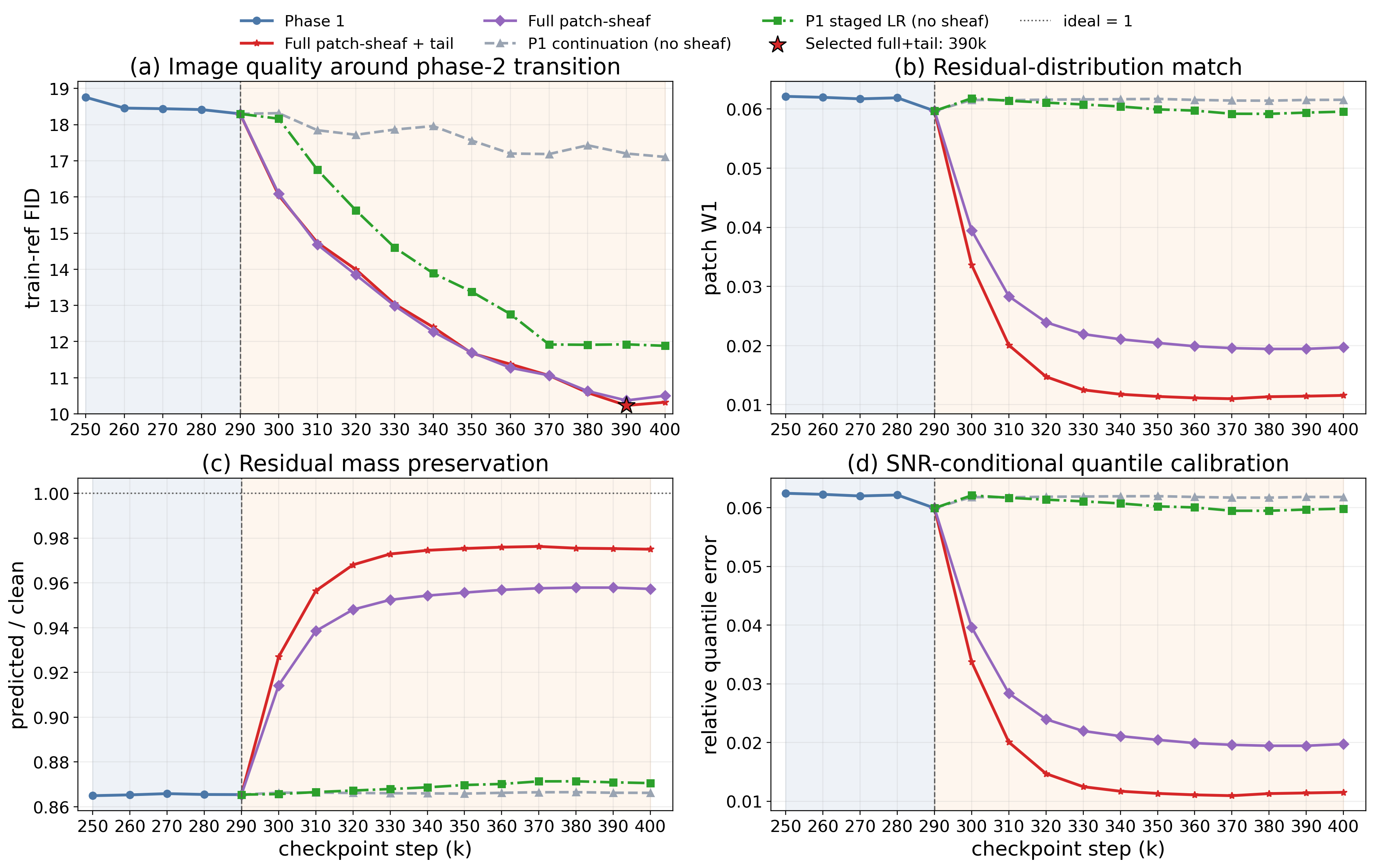}
    \caption{
    Phase-1 to phase-2 training dynamics on LSUN-Church. The dashed vertical
    line marks the selected phase-1 checkpoint used to initialize all phase-2
    branches. Panel (a) shows the FID trajectories, while panels (b)--(d) show
    residual-distribution \(W_1\), the predicted-clean-to-clean residual mass
    ratio, and SNR-conditional quantile calibration error. The joint trajectory
    analysis selects the tail-localized checkpoint at 390k total steps.
    }
    \label{fig:lsun_phase_transition}
\end{figure*}

\begin{figure*}[t]
    \centering
    \includegraphics[
        width=\linewidth,
        height=0.64\textheight,
        keepaspectratio
    ]{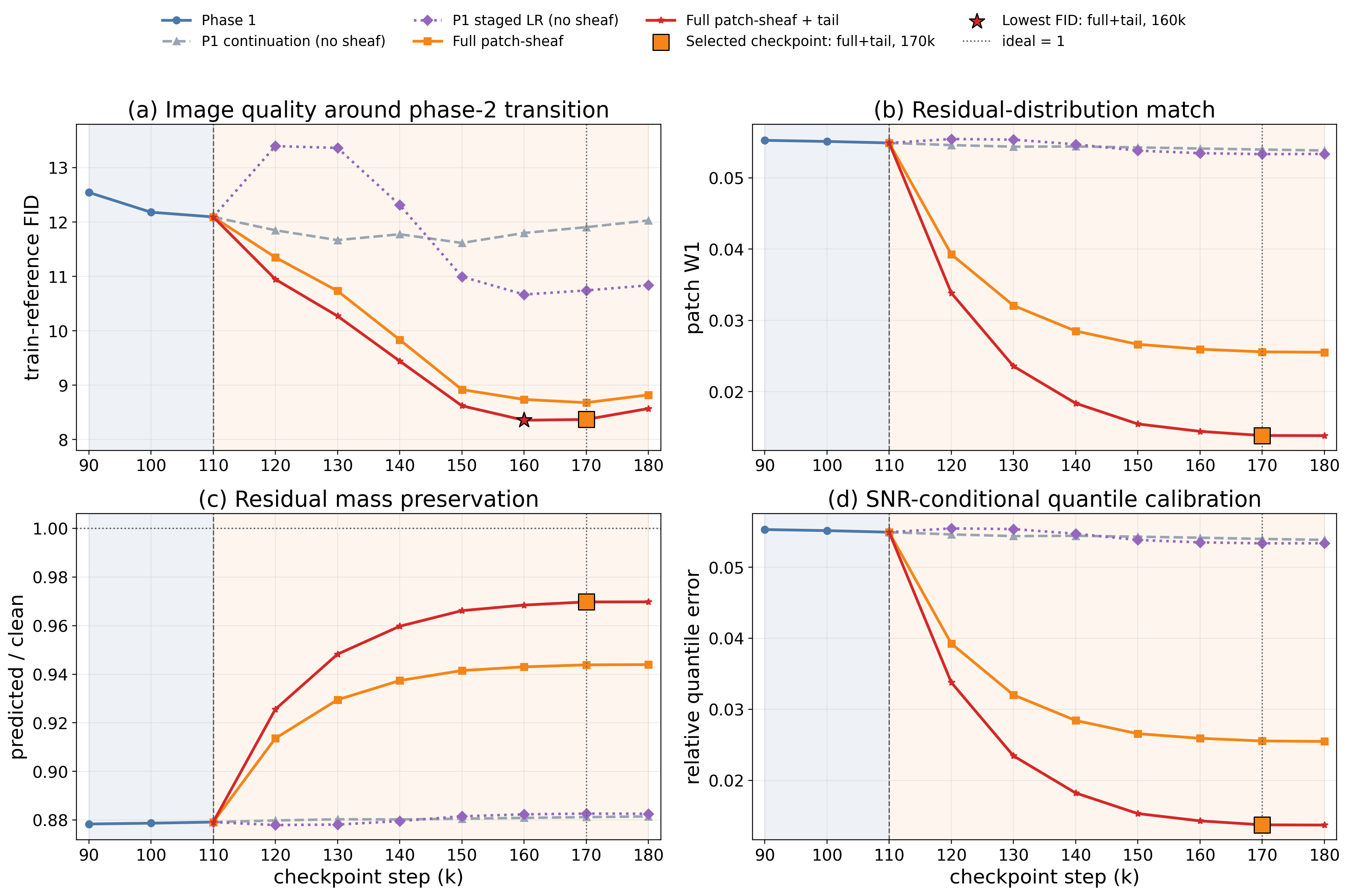}
    \caption{
    Phase-1 to phase-2 training dynamics on BDD100K. The dashed vertical line
    marks the selected phase-1 checkpoint used to initialize all phase-2
    branches. Panel (a) shows the FID trajectories, while panels (b)--(d) show
    residual-distribution \(W_1\), the predicted-clean-to-clean residual mass
    ratio, and SNR-conditional quantile calibration error. Although the
    tail-localized branch attains a marginally lower FID at 160k, the joint
    trajectory analysis selects 170k as the overall stopping point.
    }
    \label{fig:bdd100k_phase_transition}
\end{figure*}

\cref{fig:lsun_phase_transition} and~\cref{fig:bdd100k_phase_transition} complement the representative DeepGlobe
training-dynamics analysis in the main paper. For both datasets, the
phase-2 stopping point is selected by jointly considering FID,
residual-distribution \(W_1\), the predicted-clean-to-clean residual mass
ratio, and SNR-conditional quantile calibration error. This criterion selects
the tail-localized checkpoint at 390k total steps for LSUN-Church and 170k for
BDD100K. On BDD100K, although the 160k checkpoint attains a marginally lower
FID, the 170k checkpoint provides the strongest overall balance across the four
monitored trajectories.

\subsection{Domain-Alignment Ablation on FFHQ}
\label{app:ffhq_domain_alignment}

\begin{figure*}[t]
    \centering
    \includegraphics[
        width=\linewidth,
        height=0.64\textheight,
        keepaspectratio
    ]{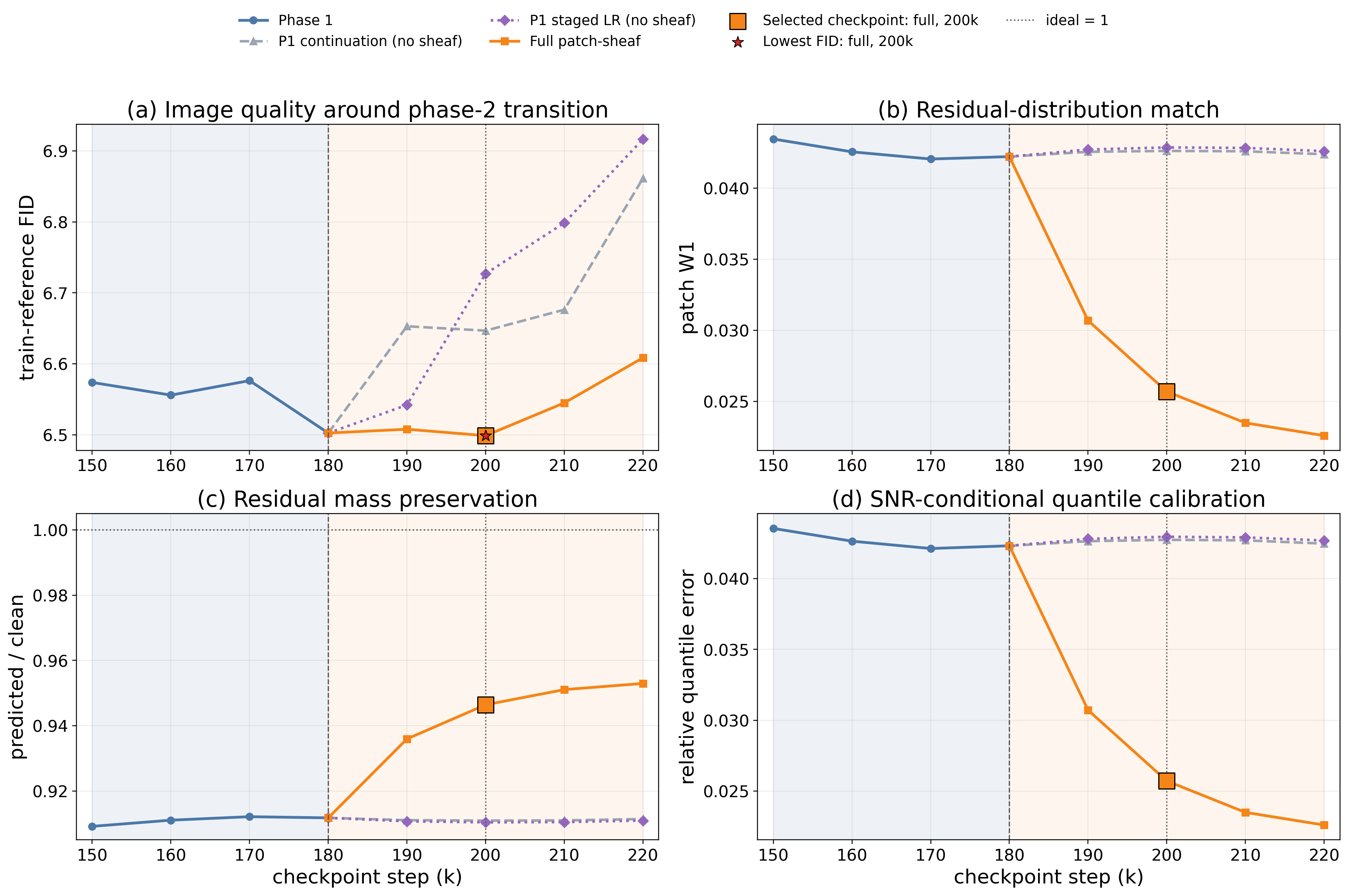}
    \caption{
    \textbf{FFHQ domain-alignment ablation.}
    All phase-2 branches start from the same 180k checkpoint. Full patch-sheaf
    training slightly improves FID and more substantially improves residual
    calibration relative to ordinary and staged-LR no-sheaf continuations.
    }
    \label{fig:ffhq_phase_transition}
\end{figure*}

We use FFHQ as a domain-alignment ablation because its comparatively
homogeneous and globally constrained facial structure provides less scope for
the extended cross-region patch relations to contribute than the complex
spatial layouts of DeepGlobe and street-scene datasets. As shown in~\cref{fig:ffhq_phase_transition}, full patch-sheaf fine-tuning improves
both FID and residual calibration relative to ordinary and staged-LR no-sheaf
continuations initialized from the same phase-1 checkpoint. The improvement is
smaller than on the other datasets, which is consistent with the patch-sheaf
inductive bias being especially beneficial for domains containing extended
boundaries, connectivity patterns, and heterogeneous neighbouring regions.
Nevertheless, the FFHQ results demonstrate that the method remains beneficial
even when the data are less strongly aligned with this spatial inductive bias.

\subsection{Incremental Analysis of the Patch-Sheaf Objective}
\label{app:block_ablation}

We evaluate the three objective blocks cumulatively using independently trained
phase-2 branches. Within each dataset, every branch starts from the same
phase-1 checkpoint, follows the same staged-LR schedule, and is evaluated at
the matched total step used in the main paper: 100k for DeepGlobe, 390k for
LSUN-Church, and 170k for BDD100K. The enabled blocks remain active throughout
training; they are not introduced sequentially within one run. This controls
for initialization, optimization schedule, and training duration, without
per-variant checkpoint selection.

\begin{table*}[t]
\centering
\caption{
Cumulative block ablation using 50k samples at matched checkpoints. Blocks are
added cumulatively. KID is multiplied by \(10^3\). Bold marks the best result
per dataset.
}
\label{tab:block_ablation}
\footnotesize
\setlength{\tabcolsep}{3.0pt}
\renewcommand{\arraystretch}{0.95}
\setlength{\aboverulesep}{0.2ex}
\setlength{\belowrulesep}{0.2ex}

\begin{tabular*}{\textwidth}{
@{\extracolsep{\fill}}lllccc|cccccc@{}
}
\toprule
Dataset & Step & Variant
& I & II & III
& FID $\downarrow$
& KID $\downarrow$
& CMMD $\downarrow$
& R $\uparrow$
& Cov. $\uparrow$
& sFID $\downarrow$ \\
\midrule

\multirow{4}{*}{DeepGlobe}
& \multirow{4}{*}{100k}
& P1 \(+\) staged LR
& \xmark & \xmark & \xmark
& 84.083 & 68.00 & 1.8276 & 0.169 & 0.438 & 41.659 \\
&
& Block I
& \cmark & \xmark & \xmark
& 82.589 & 65.87 & 1.8291 & 0.185 & 0.424
& \textbf{41.621} \\
&
& Blocks I--II
& \cmark & \cmark & \xmark
& 78.740 & 61.12 & \textbf{1.7820}
& \textbf{0.190} & 0.438 & 42.575 \\
&
& Blocks I--III
& \cmark & \cmark & \cmark
& \textbf{77.787} & \textbf{59.79} & 1.7882
& 0.187 & \textbf{0.446} & 42.516 \\
\midrule

\multirow{4}{*}{LSUN-Church}
& \multirow{4}{*}{390k}
& P1 \(+\) staged LR
& \xmark & \xmark & \xmark
& 12.080 & 8.84 & 2.2999 & 0.408 & 0.741 & 27.664 \\
&
& Block I
& \cmark & \xmark & \xmark
& 11.279 & 8.15 & 2.2283 & 0.433 & 0.744 & 26.548 \\
&
& Blocks I--II
& \cmark & \cmark & \xmark
& 10.559 & 7.44 & 2.1925 & 0.445
& \textbf{0.746} & 25.284 \\
&
& Blocks I--III
& \cmark & \cmark & \cmark
& \textbf{10.337} & \textbf{7.13} & \textbf{2.1750}
& \textbf{0.446} & \textbf{0.746} & \textbf{25.253} \\
\midrule

\multirow{4}{*}{BDD100K}
& \multirow{4}{*}{170k}
& P1 \(+\) staged LR
& \xmark & \xmark & \xmark
& 10.642 & 7.43 & 1.2445 & 0.449 & 0.845 & 17.156 \\
&
& Block I
& \cmark & \xmark & \xmark
& 10.033 & 6.84 & 1.2144 & 0.456 & 0.858 & 16.797 \\
&
& Blocks I--II
& \cmark & \cmark & \xmark
& 9.120 & 5.95 & 1.2006 & 0.465 & 0.876 & 16.454 \\
&
& Blocks I--III
& \cmark & \cmark & \cmark
& \textbf{8.614} & \textbf{5.54} & \textbf{1.1926}
& \textbf{0.470} & \textbf{0.880} & \textbf{16.427} \\
\bottomrule
\end{tabular*}
\end{table*}
\cref{tab:block_ablation} shows monotonic FID and KID improvements as the
three blocks are added. Relative to staged LR, Block I reduces FID by
\(1.8\%\), \(6.6\%\), and \(5.7\%\) on DeepGlobe, LSUN-Church, and BDD100K,
respectively. Block II provides further reductions of \(4.7\%\), \(6.4\%\),
and \(9.1\%\), while Block III contributes another \(1.2\%\), \(2.1\%\), and
\(5.5\%\). Overall, Blocks I--III reduce FID by \(7.5\%\), \(14.4\%\), and
\(19.1\%\) relative to staged LR. Despite small dataset-dependent fluctuations
in secondary metrics, every added block improves FID and KID, supporting the
complete objective.

\subsection{Zero-Residual versus Clean-Target Matching}
\label{app:zero_residual_ablation}

We directly test the motivation for clean-target residual matching on
DeepGlobe. For \(A\in\{E,P,C\}\), the zero-residual variant minimizes the
transformed predicted relation energy, whereas the proposed objective matches
it to the corresponding clean relation energy:
\begin{equation}
\begin{aligned}
\mathcal{L}_{A}^{\mathrm{zero}}
&=
\operatorname{mean}_{i}
\phi\!\left(\varepsilon_{A,i}(\hat{x}_0)\right),\\
\mathcal{L}_{A}^{\mathrm{match}}
&=
\operatorname{mean}_{i}
\left[
\phi\!\left(\varepsilon_{A,i}(\hat{x}_0)\right)
-
\phi\!\left(\varepsilon_{A,i}(x_0)\right)
\right]^2,
\end{aligned}
\label{eq:zero_vs_clean_target}
\end{equation}
where \(\phi(s)=\sqrt{\max(s,\epsilon)}\). Thus,
\(\mathcal{L}_{A}^{\mathrm{zero}}\) directly suppresses relation energies,
whereas \(\mathcal{L}_{A}^{\mathrm{match}}\) preserves the nonzero
incompatibilities observed in clean latents.
We compare the staged-LR no-sheaf control with zero-residual and clean-target
variants at three cumulative objective depths: Block I, Blocks I--II, and
Blocks I--III. Every branch starts from the same 50k phase-1 checkpoint,
follows the same staged learning-rate schedule, and is evaluated at 100k total
steps. At each depth, Block-I relation matching is replaced by direct
transformed-energy suppression. Blocks II
and III, when enabled, retain their original clean-distribution and spatial
matching objectives. Adaptive restrictions, relation weights, section
statistics, the SNR gate, and all other settings are held fixed. Fixed-probe
diagnostics use identical clean images, timesteps, and noise realizations.

\begin{table*}[t]
\centering
\caption{
DeepGlobe zero-residual ablation at 100k total steps. Mean metrics average
\(t\in\{150,225,250\}\). At each cumulative depth, Block-I relation
matching is replaced by direct transformed-energy suppression;
other enabled terms retain their original objectives. Lower \(W_1\) is
better, and the residual-mass ratio should approach one. Bold marks the better
target at each depth.
}
\label{tab:zero_residual_details}
\small
\setlength{\tabcolsep}{4pt}
\renewcommand{\arraystretch}{1.08}
\begin{tabular}{llcccc}
\toprule
Depth & Block-I target
& Mean \(W_1\downarrow\)
& Mean ratio \(\to1\)
& \(W_1\), \(t=250\downarrow\)
& Ratio, \(t=250\to1\) \\
\midrule
No sheaf & Staged-LR control
& 0.0832 & 0.782 & 0.1064 & 0.719 \\
\midrule

\multirow{2}{*}{Block I}
& Zero residual
& 0.0999 & 0.737 & 0.1299 & 0.657 \\
& Clean target
& \textbf{0.0665} & \textbf{0.829}
& \textbf{0.0822} & \textbf{0.788} \\
\midrule

\multirow{2}{*}{Blocks I--II}
& Zero residual
& 0.0536 & 0.862 & 0.0638 & 0.835 \\
& Clean target
& \textbf{0.0274} & \textbf{0.934}
& \textbf{0.0272} & \textbf{0.937} \\
\midrule

\multirow{2}{*}{Blocks I--III}
& Zero residual
& 0.0451 & 0.885 & 0.0519 & 0.868 \\
& Clean target
& \textbf{0.0223} & \textbf{0.948}
& \textbf{0.0208} & \textbf{0.954} \\
\bottomrule
\end{tabular}
\end{table*}

At Block I, zero-residual minimization performs worse than the staged-LR
control, increasing residual \(W_1\) and moving the residual-mass ratio farther
from one. Clean-target matching instead reduces mean \(W_1\) by \(33.4\%\)
relative to the zero-residual variant and better preserves residual mass.
Blocks II and III partially counteract zero-residual suppression through their
distributional and spatial objectives; nevertheless, clean-target matching
remains consistently superior at every cumulative depth. Its mean-\(W_1\)
reduction over zero-residual minimization increases to \(48.9\%\) with
Blocks I--II and \(50.6\%\) with Blocks I--III, while the corresponding mass
ratios improve from \(0.862\) to \(0.934\) and from \(0.885\) to \(0.948\).
These results directly support preserving clean, nonzero relation energies
rather than forcing patch incompatibilities to vanish. These results show that zero-residual minimization suppresses data-like
residual variation, a failure mode consistent with latent oversmoothing.
Clean-target matching avoids this collapse by preserving the nonzero relation
energies observed in clean latents.

\subsection{Relation-Level Sheaf Geometry versus Residual Calibration}
\label{app:geometry_attribution}

The cumulative ablation measures the benefit of adding each block, but does not
separate relation-level sheaf geometry from fixed-map residual calibration. We
therefore train an additional \emph{Blocks II+III only} DeepGlobe branch. It
retains the incident-energy distribution, location-band, and spatial
sliced-Wasserstein objectives, while disabling Block I clean-target relation
matching, adaptive edge restrictions, restriction regularization, and section
statistics. All branches start from the same 50k phase-1 checkpoint, use the
same staged learning-rate schedule, and are evaluated at 100k total steps with
50k generated samples.

\begin{table*}[t]
\centering
\caption{DeepGlobe geometry attribution at the matched 100k checkpoint using
50k generated samples. KID is multiplied by \(10^3\).}
\label{tab:geometry_attribution}
\footnotesize
\setlength{\tabcolsep}{2.6pt}
\renewcommand{\arraystretch}{0.86}
\begin{tabular*}{\linewidth}{@{\extracolsep{\fill}}lccccccc@{}}
\toprule
Method & FID\(\downarrow\) & KID\(\downarrow\) & CMMD\(\downarrow\) &
Rec.\(\uparrow\) & Cov.\(\uparrow\) & sFID\(\downarrow\) &
Prec.\(\uparrow\) \\
\midrule
Staged LR & 84.083 & 68.00 & 1.8276 & 0.169 & 0.438 & \textbf{41.659} & \textbf{0.349} \\
Blocks II+III only & 78.635 & 60.60 & \textbf{1.7710} & 0.180 & \textbf{0.464} & 42.859 & 0.339 \\
Blocks I--III & \textbf{77.787} & \textbf{59.79} & 1.7882 & \textbf{0.187} & 0.446 & 42.516 & 0.330 \\
\bottomrule
\end{tabular*}
\end{table*}

Blocks II+III alone reduce FID by \(6.5\%\) relative to staged LR, showing that
fixed-map distributional and spatial calibration provide a substantial gain.
Adding Block I further reduces FID by \(1.1\%\) and KID by \(1.3\%\), while
raising recall from \(0.180\) to \(0.187\). CMMD and coverage instead favor
Blocks II+III alone. Thus, Block I's clean-target relation matching, adaptive
edge maps, restriction regularization, and section statistics make an
additional but smaller contribution, with complementary metric trade-offs.

\subsection{Extra Qualitative Results}
\label{app:extra-qualit}

\begin{figure*}[t]
\centering
\includegraphics[
    width=\linewidth,
    height=0.64\textheight,
    keepaspectratio
]{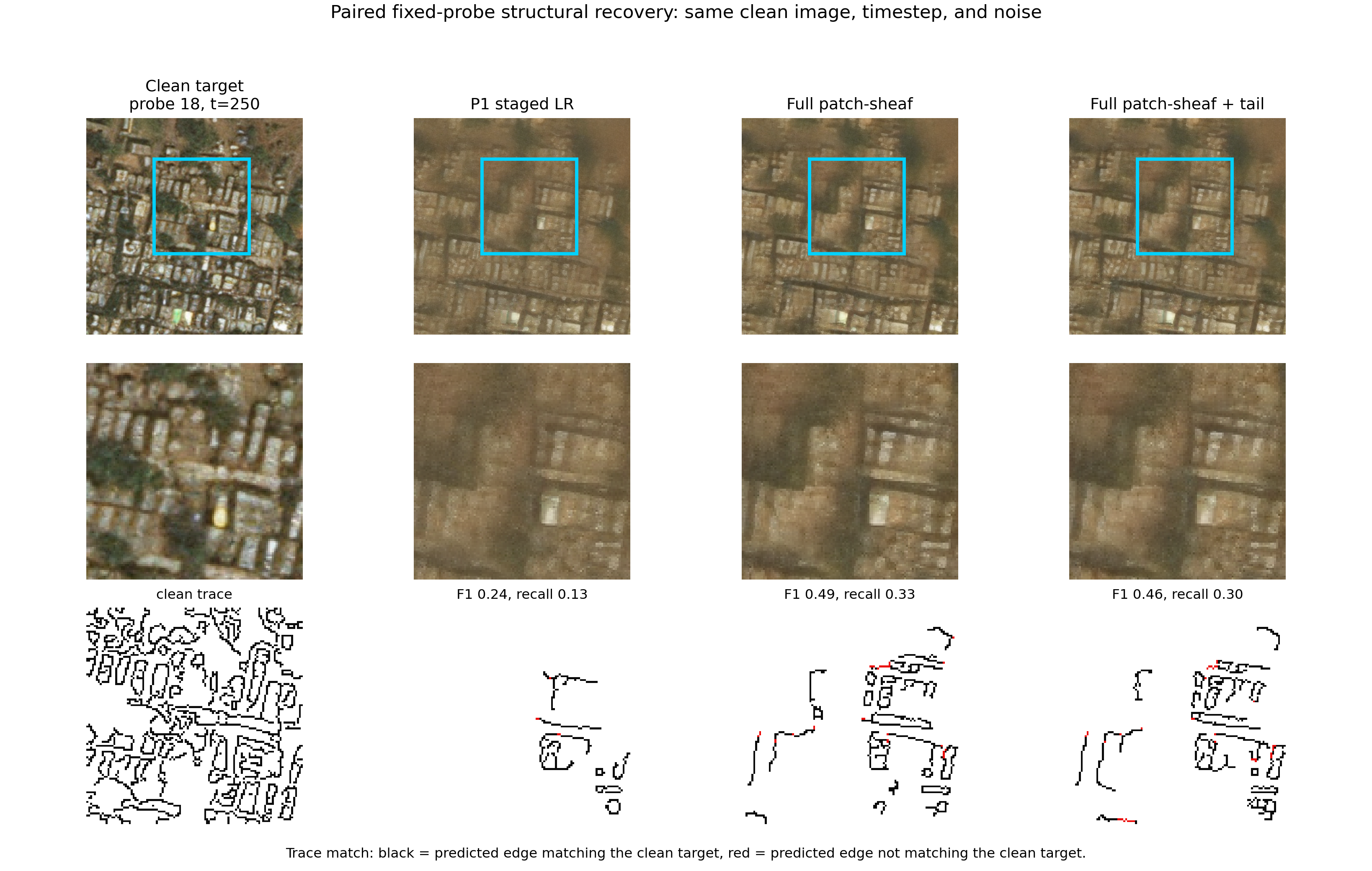}
\caption{
Paired structural recovery from the same noisy latent. Black edges match the
clean target; red edges are predicted but not target-aligned. Patch-sheaf
models recover more target-aligned structure than the staged-LR control.
}
\label{fig:paired_structural_recovery}
\end{figure*}

\paragraph{Paired structural recovery.}
\cref{fig:paired_structural_recovery} visualizes the micro-level effect
on a fixed diagnostic probe. All methods receive the same clean target $x_0$,
timestep $t=250$, and noise realization $\epsilon$. The sheaf models recover
more target-aligned structural edges than the staged-LR control, indicating
better preservation of local structures in the decoded image space.

\begin{figure*}[t]
    \centering
    \includegraphics[width=\linewidth]
    {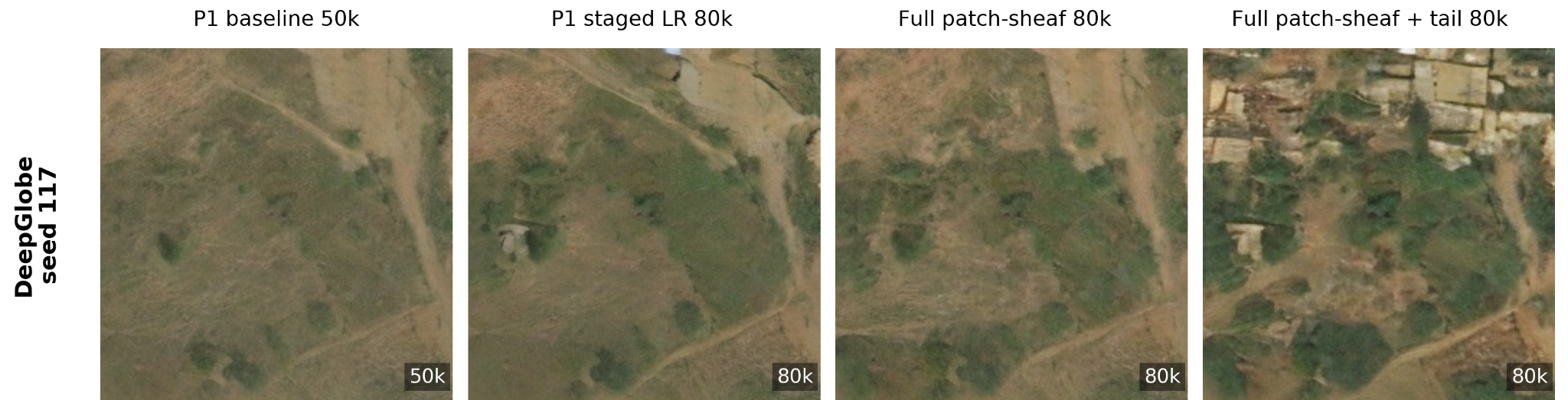}
    \caption{
    Matched DeepGlobe fixed-seed example. The sheaf variants show clearer
    land-cover separation and stronger local contrast than staged LR.
    }
    \label{fig:deepglobe_additional_qualitative}
\end{figure*}

\paragraph{Additional fixed-seed generation.}
\cref{fig:deepglobe_additional_qualitative} provides the corresponding
DeepGlobe comparison omitted from the main qualitative figure.

\subsection{Sensitivity Analysis on BDD100K}
\label{app:bdd100k_sensitivity}

We perform a one-factor-at-a-time sensitivity analysis of the phase-2 training
configuration on BDD100K. We vary the learning-rate-shock interval, active
signal-to-noise ratio (SNR) window, and one primary weight from each auxiliary
block. Patch resolution is examined separately in
Appx.~\ref{app:cross_dataset_patch_resolution}, because it changes the
spatial discretization of the patch complex and exhibits a stronger,
dataset-dependent effect.

A learning-rate shock starts a new training segment with a reset optimizer
state and the learning rate prescribed by the phase-2 schedule; the reference
configuration uses 10k-step intervals. All variants start from the same
selected phase-1 checkpoint at 110k and are evaluated at 170k, giving a matched
60k-step phase-2 budget. Within each group, only the indicated parameter
varies; all remaining settings are fixed to the reference full patch-sheaf
configuration. No per-variant checkpoint selection is performed.

\begin{table*}[t]
\centering
\caption{
One-factor-at-a-time optimization and objective sensitivity on BDD100K using
50k generated samples. All variants start at 110k and are evaluated at 170k.
The dagger marks the fixed reference configuration; only the indicated
parameter varies. KID is multiplied by \(10^3\), and bold marks the best value
within each group.
}
\label{tab:bdd100k_sensitivity}
\footnotesize
\setlength{\tabcolsep}{2.0pt}
\renewcommand{\arraystretch}{0.90}

\begin{tabular}{lllccccc}
\toprule
Group
& Parameter
& Setting
& FID $\downarrow$
& KID $\downarrow$
& CMMD $\downarrow$
& Rec. $\uparrow$
& Cov. $\uparrow$ \\
\midrule

\multirow{4}{*}{Optimization}
& \multirow{4}{*}{LR-shock interval}
& None
& 9.511 & 6.464 & 1.2146 & .4700 & .8680 \\
&
& 5k
& 8.618 & 5.540 & 1.1944 & \textbf{.4738} & .8799 \\
&
& 10k $\dagger$
& \textbf{8.614} & \textbf{5.538} & \textbf{1.1926}
& .4702 & \textbf{.8801} \\
&
& 20k
& 9.528 & 6.494 & 1.2202 & .4699 & .8676 \\
\midrule

\multirow{3}{*}{Denoising}
& \multirow{3}{*}{Active SNR window}
& $[1,5]$
& 9.250 & 6.118 & 1.2190 & .4640 & .8710 \\
&
& $[0.5,10]$ $\dagger$
& 8.614 & 5.538 & 1.1926 & .4702 & .8801 \\
&
& $[0.25,20]$
& \textbf{8.363} & \textbf{5.235} & \textbf{1.1744}
& \textbf{.4755} & \textbf{.8838} \\
\midrule

\multirow{3}{*}{Block I}
& \multirow{3}{*}{$\lambda_{\mathrm{sheaf}}$}
& $0.005$
& 8.633 & 5.548 & 1.1961 & .4724 & .8807 \\
&
& $0.010$ $\dagger$
& 8.614 & 5.538 & \textbf{1.1926} & .4702 & .8801 \\
&
& $0.020$
& \textbf{8.558} & \textbf{5.495} & 1.1936
& \textbf{.4749} & \textbf{.8853} \\
\midrule

\multirow{3}{*}{Block II}
& \multirow{3}{*}{$\lambda_{\mathrm{patchdist}}$}
& $0.005$
& 8.966 & 5.872 & 1.2003 & .4715 & .8712 \\
&
& $0.010$ $\dagger$
& 8.614 & 5.538 & 1.1926 & .4702 & .8801 \\
&
& $0.020$
& \textbf{8.176} & \textbf{5.118} & \textbf{1.1885}
& \textbf{.4780} & \textbf{.8913} \\
\midrule

\multirow{3}{*}{Block III}
& \multirow{3}{*}{$\lambda_{\mathrm{jointpatch}}$}
& $0.001$
& 8.775 & 5.690 & 1.1970 & .4717 & .8785 \\
&
& $0.002$ $\dagger$
& 8.614 & 5.538 & 1.1926 & .4702 & .8801 \\
&
& $0.004$
& \textbf{8.334} & \textbf{5.274} & \textbf{1.1875}
& \textbf{.4766} & \textbf{.8850} \\
\bottomrule
\end{tabular}
\end{table*}

\cref{tab:bdd100k_sensitivity} shows that the patch-sheaf gains persist
across the tested optimization, denoising, and objective-weight settings. The
5k and 10k LR-shock intervals perform nearly identically, while the wider SNR
window and larger Block-II and Block-III weights provide moderate additional
gains. Across all tested settings, FID remains below the matched staged-LR
control reported in the main paper, indicating
robustness around the fixed reference configuration. The dagger denotes this
reference setting rather than a dataset-specific optimum. Because parameters
are varied independently, their improvements should not be interpreted as
additive.

Patch resolution produces a stronger and less uniform effect than these scalar
controls. We therefore examine it separately across all three datasets in
Appx.~\ref{app:cross_dataset_patch_resolution}.

\subsection{Patch Resolution as a Dataset-Dependent Design Choice}
\label{app:cross_dataset_patch_resolution}

Unlike the scalar controls above, patch size changes the spatial granularity of
the patch complex and its residual relations. Because the initial BDD100K
analysis showed a comparatively strong resolution effect, we repeat the
matched patch-size comparison on all three datasets. Within each dataset, only
the patch size varies; training budgets, evaluation checkpoints, and all other
settings remain fixed.

\begin{table*}[t]
\centering
\setlength{\abovecaptionskip}{2pt}
\setlength{\belowcaptionskip}{2pt}
\caption{
Cross-dataset patch-resolution analysis using 50k generated samples.
Within each dataset, only the patch size varies; all branches use matched
checkpoints and otherwise identical settings. The dagger marks the shared
reference configuration used in the main experiments. KID is multiplied by
\(10^3\); bold marks the best result per dataset.
}
\label{tab:cross_dataset_patch_resolution}

\footnotesize
\setlength{\tabcolsep}{2.6pt}
\renewcommand{\arraystretch}{0.94}
\setlength{\aboverulesep}{0.2ex}
\setlength{\belowrulesep}{0.2ex}

\begin{tabular*}{\linewidth}{
@{\extracolsep{\fill}}llccccc@{}
}
\toprule
Dataset (step)
& Patch size
& FID \(\downarrow\)
& KID \(\downarrow\)
& CMMD \(\downarrow\)
& Rec. \(\uparrow\)
& Cov. \(\uparrow\) \\
\midrule

\multirow{3}{*}{DeepGlobe (100k)}
& \(1\)
& \textbf{74.967}
& \textbf{55.73}
& 1.9930
& .131
& \textbf{.490} \\
& \(2^\dagger\)
& 77.787
& 59.79
& \textbf{1.7882}
& \textbf{.187}
& .446 \\
& \(4\)
& 83.610
& 66.51
& 1.8561
& .183
& .418 \\
\midrule

\multirow{3}{*}{LSUN-Church (390k)}
& \(1\)
& 13.447
& 10.54
& \textbf{2.1161}
& .401
& .654 \\
& \(2^\dagger\)
& \textbf{10.337}
& \textbf{7.13}
& 2.1750
& \textbf{.446}
& \textbf{.746} \\
& \(4\)
& 11.934
& 8.76
& 2.2405
& .424
& .732 \\
\midrule

\multirow{3}{*}{BDD100K (170k)}
& \(1\)
& \textbf{6.828}
& \textbf{4.08}
& \textbf{1.1676}
& \textbf{.483}
& \textbf{.909} \\
& \(2^\dagger\)
& 8.614
& 5.54
& 1.1926
& .470
& .880 \\
& \(4\)
& 10.549
& 7.44
& 1.2288
& .459
& .848 \\
\bottomrule
\end{tabular*}
\end{table*}

\cref{tab:cross_dataset_patch_resolution} reveals a dataset-dependent
scale preference rather than a universal optimum. Size \(2\) gives the
strongest overall LSUN-Church results and a balanced DeepGlobe profile. Size
\(1\) improves all reported BDD100K metrics and improves DeepGlobe FID, KID,
and coverage, but increases CMMD and reduces recall. Size \(4\) is never optimal.
Thus, size \(2\) remains a reasonable shared reference configuration, while
finer discretization provides substantial headroom on dense street scenes.

\subsection{Additional SNR-Conditional Residual Diagnostics}
\label{app:additional_residual_diagnostics}

\begin{figure*}[t]
    \centering
    \includegraphics[width=\linewidth]
    {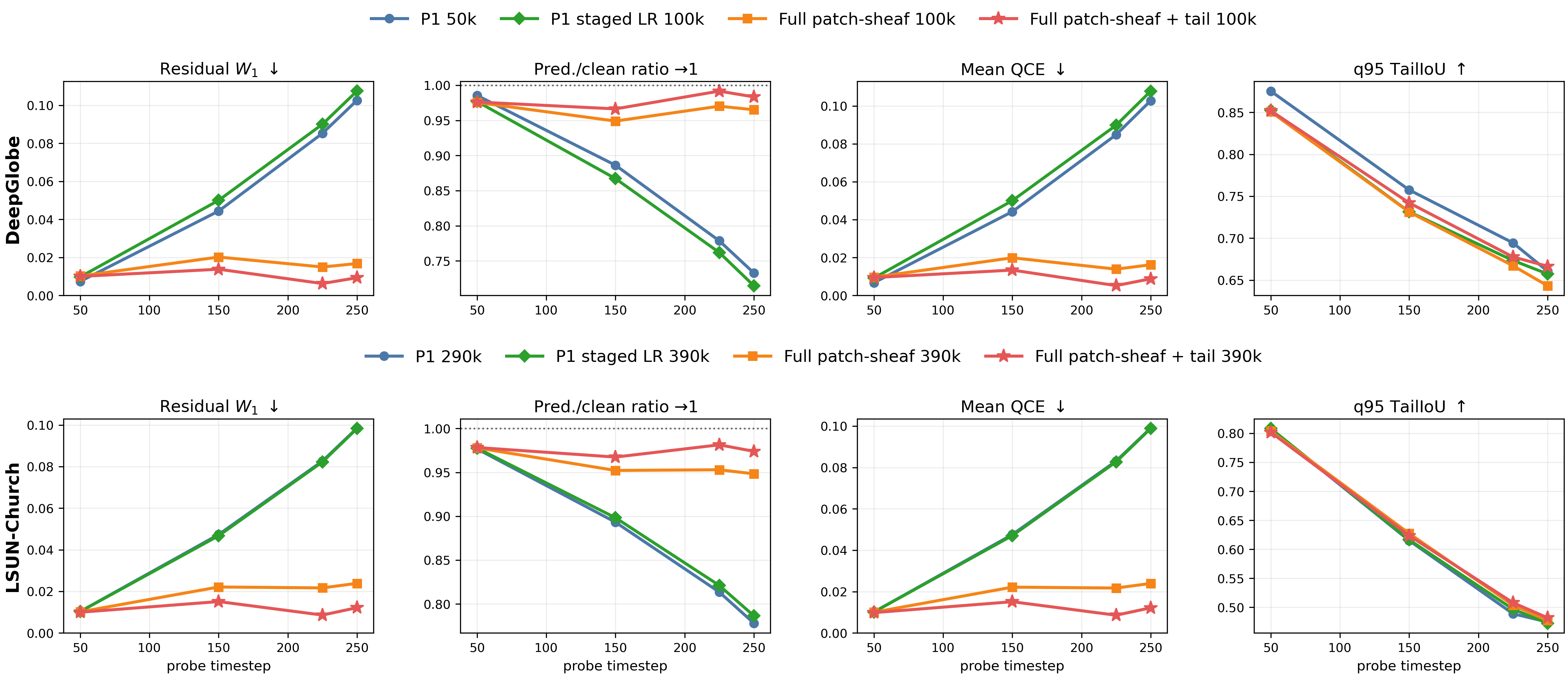}
    \caption{
    Fixed-probe SNR diagnostics on DeepGlobe (top) and LSUN-Church (bottom).
    Lower \(W_1\)/QCE, ratio near one, and higher q95 TailIoU are better.
    }
    \label{fig:snr_residual_deepglobe_lsun}
   
\end{figure*}

\cref{fig:snr_residual_deepglobe_lsun} complements the main-paper
BDD100K residual diagnostics with DeepGlobe and LSUN-Church. All methods are evaluated on the same fixed probe of clean images,
timesteps, and noise realizations. On both datasets, the no-sheaf controls show
increasing residual mismatch at higher-noise timesteps, whereas patch-sheaf
training reduces residual \(W_1\) and QCE, keeps the predicted-clean/clean mass
ratio closer to one, and improves high-residual localization. The \(+\)tail
variant provides the strongest overall residual calibration.

\end{document}